\documentclass[letterpaper]{article} 
\usepackage{aaai2027}  
\usepackage[hyphens]{url}  
\usepackage{graphicx} 
\usepackage{natbib}  
\usepackage{caption} 
\usepackage{algorithm}
\usepackage[noend]{algpseudocode}

\usepackage{newfloat}
\usepackage{listings}
\DeclareCaptionStyle{ruled}{labelfont=normalfont,labelsep=colon,strut=off} 
\floatstyle{ruled}
\newfloat{listing}{tb}{lst}{}
\floatname{listing}{Listing}

\usepackage{booktabs}
\usepackage{multirow}

\usepackage{amsmath}
\usepackage{amsthm}
\newtheorem{theorem}{Theorem}
\newtheorem{lemma}{Lemma}
\usepackage{comment}

\newif\ifcomments
\commentstrue 

\title{Complete Conflict-Based Search for Multi-Agent Path Finding}
\author{
    Roi Yehoshua, Ariel Felner, Roni Stern
}
\affiliations{
    The Stein Faculty of Computer and Information Science\\
    Ben-Gurion University of the Negev
}
\begin{document}

\maketitle

\begin{abstract}
Conflict-Based Search (CBS) is a widely used optimal algorithm for the multi-agent pathfinding problem (MAPF), with numerous variants and extensions. However, CBS is not complete: on unsolvable instances, it may indefinitely postpone the same underlying conflict without detecting infeasibility. We introduce CBS*, an extension of CBS that can detect unsolvable MAPF instances by identifying persistent interactions between agents, selectively merging them into meta-agents, and planning their paths jointly using a complete low-level solver. We prove that CBS* preserves the optimality of CBS while also guaranteeing termination on all instances. Our experiments demonstrate the effectiveness of CBS* in proving unsolvability, detecting all 960 unsolvable instances within the time limit and achieving the lowest mean runtime among the evaluated state-of-the-art complete and optimal solvers, including LaCAM*, EPEA*, and ODrM*. On standard solvable benchmarks, CBS* achieves a substantially higher completion rate and lower mean capped runtime than all other complete and optimal solvers, and even obtains optimal solutions faster than LaCAM obtains feasible solutions on nearly 20\% of the instances.
\end{abstract}

\begin{links}
    \link{Code}{https://github.com/roiyeho/cbs-star}
\end{links}

\section{Introduction}
Multi-Agent Path Finding (MAPF) is a fundamental problem in multi-agent systems, where the objective is to find collision-free paths for a set of agents from given start locations to specified goal locations~\cite{stern2019multi}. MAPF arises in a wide range of real-world applications, including warehouse automation~\cite{zhang2023multi}, robotics~\cite{yan2025multi}, autonomous driving~\cite{yan2024multi}, and aircraft taxiing~\cite{yang2026multi}.

Two fundamental desirable properties of a MAPF solver are \emph{completeness} and \emph{optimality}. A complete MAPF solver is guaranteed to terminate on every instance, returning a collision-free solution when one exists and reporting that no solution exists otherwise. An optimal solver guarantees that any returned solution minimizes a specified objective, such as sum-of-costs (SOC) or makespan. Many MAPF solvers provide only one of these guarantees, or satisfy a weaker form of completeness sometimes referred to as \emph{solution completeness}: they are guaranteed to find a solution when one exists, but may continue searching indefinitely on an unsolvable instance rather than certifying infeasibility.

Conflict-Based Search (CBS)~\cite{sharon2015conflict} is an optimal MAPF algorithm based on a two-level search structure: the high-level search resolves conflicts by imposing constraints on agents' movements,
while the low-level search plans optimal paths for individual agents subject to these constraints. This allows CBS to resolve interactions incrementally without searching the full joint configuration space. However, this same structure creates a difficulty on unsolvable instances. When no conflict-free solution exists, CBS may continue expanding its high-level constraint tree (CT) indefinitely, repeatedly adding constraints that merely shift the same underlying conflicts to later time steps rather than proving that the instance is unsolvable.

This limitation was already noted by the original authors of CBS~\cite{sharon2015conflict}, who suggested running a separate feasibility algorithm before invoking CBS. However, this approach introduces additional computational overhead and requires a suitable complete MAPF solver, which may not be available for some MAPF variants.

In this paper, we introduce CBS*, a complete variant of CBS that identifies persistent interactions between agents and selectively merges them into meta-agents. CBS* plans the paths of the merged agents jointly using a complete low-level solver to determine whether the interaction is resolvable. If the merged agents cannot reach their goals jointly, CBS* can conclude that the entire MAPF instance is unsolvable.

Unlike solvers that search the global configuration space, CBS* can exploit \emph{localized infeasibility}. In particular, when unsolvability is caused by a small subset of interacting agents---for example, two agents attempting to exchange positions in a one-cell-wide corridor---CBS* can identify and merge the relevant agents and certify infeasibility within this small joint subproblem. Conversely, global solvers such as A*+OD \cite{standley2010finding}, EPEA* \cite{goldenberg2014enhanced}, and LaCAM* \cite{okumura2023improving}, may need to explore configurations involving all agents, including agents that are unrelated to the deadlock. This can cause a combinatorial increase in the search space, resulting in substantially greater search effort as the number of unrelated agents grows.

Selective merging can also benefit solvable instances. By resolving persistent interactions within small meta-agents, CBS* can avoid repeatedly handling their mutual conflicts at the high level, potentially reducing the size of the CT.

We prove the completeness and optimality of CBS* and evaluate it on a new benchmark comprising six classes of unsolvable MAPF instances. CBS* proves infeasibility more efficiently overall than all other evaluated complete solvers. On solvable instances from the MovingAI benchmark, CBS* substantially outperforms the other complete and optimal solvers while closely matching the runtime of CBS.

\section{Related Work}
MAPF algorithms make different trade-offs among solution quality, scalability, and completeness. Coupled methods such as A*+OD \cite{standley2010finding}, ICTS \cite{sharon2013increasing}, and EPEA* \cite{goldenberg2014enhanced} plan for all agents jointly, while subdimensional methods such as M*~\cite{wagner2015subdimensional} and ODrM*~\cite{ferner2013odrm} selectively couple agents that require coordination. These methods provide optimality and completeness guarantees but often scale
poorly as the number of agents increases.

Decoupled and prioritized methods~\cite{silver2005cooperative, chan2023greedy} generally improve scalability at the cost of completeness or optimality, while bounded- and unbounded-suboptimal methods trade solution quality for faster search \cite{barer2014suboptimal, li2021eecbs, li2022mapflns2}. LaCAM~\cite{okumura2023lacam} is a fast and scalable complete solver without guarantees on solution quality, while its anytime extension, LaCAM*~\cite{okumura2023improving}, guarantees
eventual optimality for additive transition-cost objectives, such as sum-of-loss and makespan.

Conflict-Based Search (CBS) \cite{sharon2012conflict, sharon2015conflict} is one of the most influential optimal MAPF algorithms. By resolving conflicts selectively rather than explicitly searching the full joint configuration space, CBS has demonstrated strong empirical performance across diverse map topologies, agent densities, and problem settings. Its success has inspired numerous variants that improve its practical performance, including meta-agent merging \cite{sharon2012meta}, conflict prioritization, bypassing, and merge-and-restart \cite{boyarski2015icbs}, stronger high-level heuristics \cite{felner2018adding}, disjoint splitting \cite{li2019disjoint}, and symmetry reasoning \cite{li2019symmetry}. 

Other CBS extensions address broader MAPF formulations, including combined target assignment and path finding \cite{honig2018conflict}, large agents \cite{li2019multi}, continuous-time MAPF \cite{andreychuk2022multi}, and environments with unassigned agents~\cite{felner2026blue}. Collectively, these variants and extensions substantially improve the efficiency and applicability of CBS, but they do not address its lack of a termination guarantee on unsolvable instances.\footnote{A preprint proposes temporally-relative duplicate pruning (TRDP) to address the incompleteness of
CBS~\cite{walker2024completeness}. However, our counterexample in Appendix~\ref{app:trdp} shows that TRDP does not guarantee termination on all instances. Unlike CBS*, TRDP relies on global loop detection and may generate one CT child per agent.}

\section{Problem Formulation}\label{sec:problem-formulation}
A Multi-Agent Path Finding (MAPF) instance is defined by a finite graph $G = (V, E)$ and a set of agents $A = \{a_1, \ldots, a_k\}$. Each vertex $v \in V$ represents a possible location, and each edge $(u,v) \in E$ represents a valid transition between two locations. Each agent $a_i$ is assigned a start vertex $s_i \in V$ and a goal vertex $g_i \in V$.  We assume that the start vertices are pairwise distinct, as are the goal vertices. Time is discrete, and every agent begins at its start vertex at time $0$.

At each time step, an agent may either wait at its current vertex or move to an adjacent vertex. A path for agent $a_i$ is therefore a sequence of vertices $\pi_i = \langle v_i^0, v_i^1, \ldots, v_i^{T_i} \rangle$, where $v_i^0 = s_i$, $v_i^{T_i} = g_i$, and, for every $0 \leq t < T_i$, either $v_i^{t+1} = v_i^t$ or $(v_i^t, v_i^{t+1}) \in E$. Here, $T_i$ is the first time step from which the agent remains at its goal permanently. Paths are therefore implicitly extended by waiting at the goal, so that $v_i^t = g_i$ for all $t\geq T_i$.

A solution to a MAPF instance is a set of paths $\Pi = \{\pi_1, \ldots, \pi_k\}$, one for each agent, such that all agents reach their goals and no conflicts occur between any pair of paths. We consider the two standard types of MAPF conflicts: (1) a \textit{vertex conflict}, where two agents occupy the same vertex at the same time ($v_i^t = v_j^t$); and (2) an \textit{edge-swap conflict}, where two agents traverse the same edge in opposite directions between consecutive time steps ($v_i^t = v_j^{t+1}$ and $v_j^t = v_i^{t+1}$, with $v_i^t \neq v_j^t$).

Several objective functions have been studied in the MAPF literature. In this paper, we optimize the \emph{sum-of-loss} (SOL) objective~\cite{wagner2015subdimensional, okumura2023improving}, under which every move or wait action incurs a unit cost, except for waiting at the goal, which incurs zero cost. The cost of a solution $\Pi$ is therefore
\begin{equation}
    \mathrm{SOL}(\Pi) = \sum_{i=1}^{k}\mathrm{cost}(\pi_i) = \sum_{i=1}^{k}\sum_{t=0}^{T_i-1}
    \mathbf{1}[(v_i^t,v_i^{t+1})\neq(g_i,g_i)].
\end{equation}
Unlike SOL, sum-of-costs (SOC) penalizes waiting at the goal if the agent subsequently leaves it. While the original CBS formulation optimizes SOC, we adopt SOL to enable a direct comparison with more recent MAPF algorithms, such as LaCAM*. Nevertheless, the mechanisms introduced by CBS* are not inherently tied to SOL and can be adapted to other objectives, including SOC and makespan, as detailed in Appendix~\ref{sec:objective-specific-search}.

\section{Background: CBS and MA-CBS}

\subsection{Conflict-Based Search (CBS)}
CBS~\cite{sharon2015conflict} uses a two-level search mechanism that plans for agents individually and coordinates them through high-level conflict resolution. At the high level, CBS maintains a priority queue OPEN of nodes in a \emph{constraint tree} (CT), ordered by the cost of their current paths. Each CT node $N$ contains:
\begin{itemize}
    \item $N.\mathcal{C}$ is the set of constraints accumulated along the path from the root to $N$.
    \item $N.\Pi = \{\pi_1, \ldots, \pi_k\}$ is the set of paths, where $\pi_i$ is an optimal path for agent $a_i$ satisfying all constraints in $N.\mathcal{C}$ that apply to it.
    \item $N.\mathrm{cost}$ is the cost of the current set of paths under the chosen objective and is implicitly updated whenever $N.\Pi$ changes.
\end{itemize}

The root node contains no constraints. It is initialized by invoking the low-level search independently for each agent and is then inserted into OPEN. CBS repeatedly extracts a lowest-cost CT node and checks its paths for conflicts. If no conflict exists, the node represents an optimal solution. Otherwise, CBS selects a conflict and generates two child nodes, each adding a constraint for one of the conflicting agents. CBS uses the following types of constraints:
\begin{itemize}
    \item A \emph{vertex constraint} $\langle a_i, v, t\rangle$ forbids agent $a_i$ from occupying vertex $v$ at time $t$.
    \item An \emph{edge constraint} $\langle a_i, u, v, t\rangle$ forbids agent $a_i$ from traversing edge $(u,v)$ between times $t$ and $t+1$.
\end{itemize}
For each child, the low-level search recomputes an optimal path only for the agent with the new constraint, subject to all constraints accumulated for that agent along the branch. If no such path exists, the child is discarded; otherwise, it is inserted into OPEN.

An effective enhancement to CBS is \emph{bypassing} \cite{boyarski2015icbs}. Before splitting a CT node, CBS attempts to find an alternative path for one of the conflicting agents that preserves its cost and reduces the total number of conflicts. If such a path is found, it replaces the current path, thereby avoiding branching at the current CT node.

\subsection{Incompleteness of CBS}
\begin{figure}[!ht]
\centering
\includegraphics[width=0.35\columnwidth]{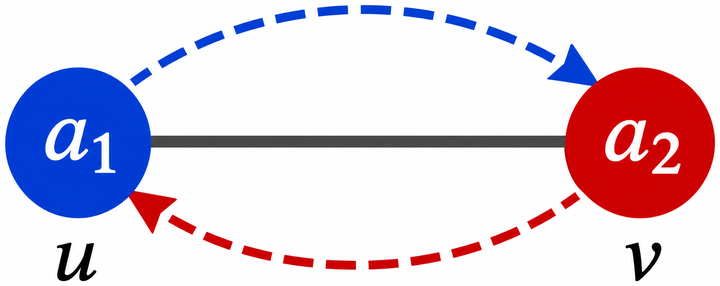}
\caption{An unsolvable two-agent swap instance.}
\label{fig:swap_conflict}
\end{figure}

CBS is guaranteed to find an optimal solution whenever one exists, but it may fail to terminate on unsolvable instances.\footnote{CBS terminates at the root if any agent has no path to its goal, e.g., when its start and goal vertices lie in different connected components. The incompleteness considered here concerns instances with individual paths for all agents but no feasible joint solution.} As a simple motivating example, consider the unsolvable two-agent swap instance shown in Figure \ref{fig:swap_conflict}, which represents the simplest case of a swap deadlock in a one-cell-wide corridor.
Agent $a_1$ starts at vertex $u$ and aims to reach $v$, while agent $a_2$ starts at $v$ and aims to reach $u$. Since the graph contains no additional vertices, the agents cannot swap positions without either colliding at a vertex or traversing the same edge in opposite directions simultaneously. 

\begin{figure}[!ht]
\centering
\includegraphics[width=1\columnwidth]{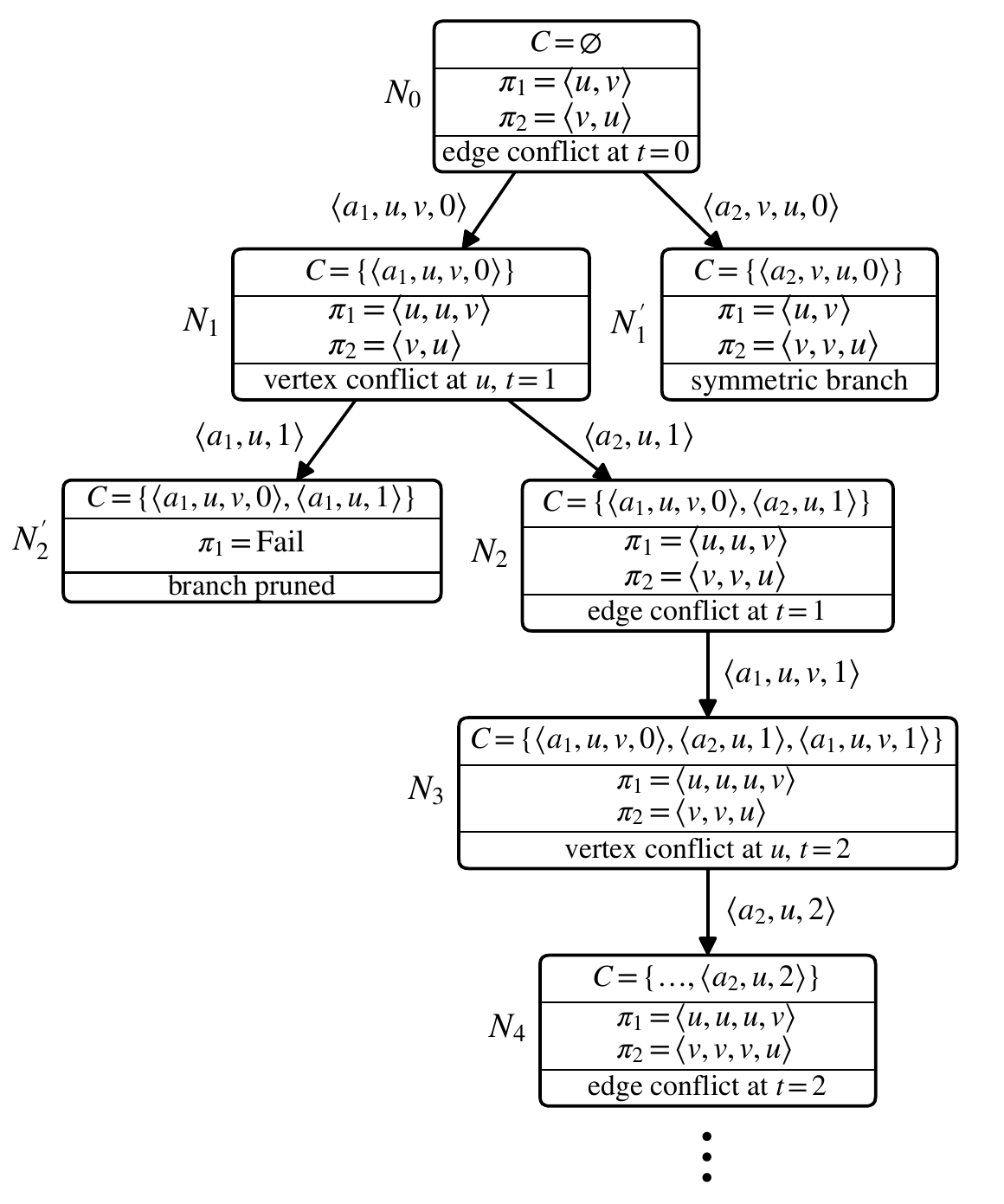}
\caption{CBS nontermination on the unsolvable two-agent swap instance. Each CT node shows its accumulated constraints $\mathcal{C}$, the agents' optimal paths $\pi_1$ and $\pi_2$ under those constraints, and the resulting conflict or pruning outcome. Each directed edge is labeled with the newly added constraint. CBS repeatedly postpones the same underlying conflict, generating an infinite branch in the CT.}
\label{fig:cbs_infinite_loop_example}
\end{figure}

Figure~\ref{fig:cbs_infinite_loop_example} illustrates CBS's behavior on this instance. At the root $N_0$, the shortest paths of $a_1$ and $a_2$ produce an edge-swap conflict. At node $N_1$, forbidding
$a_1$ from traversing $(u,v)$ at time $0$ forces it to wait at $u$, producing a vertex conflict at $t=1$. At $N_2$, forbidding $a_2$ from occupying $u$ at $t=1$ forces it to wait at $v$. The joint configuration $(u,v)$ thus reappears at $t=1$, and the original edge-swap conflict recurs. Repeating the same sequence of constraint additions generates nodes $N_3,N_4,\ldots$, indefinitely postponing the conflict
and producing an infinite branch in the CT.

\subsection{Meta-Agent CBS (MA-CBS)}
MA-CBS~\cite{sharon2012meta, sharon2015conflict} extends CBS by grouping interacting agents into \emph{meta-agents}. Initially, each agent forms a singleton meta-agent. A meta-agent is a subset of agents $m \subseteq A$ whose state is the joint configuration of its constituent agents. The low-level search
plans their paths jointly, ensuring that no internal conflicts occur. Merging thus shifts the resolution of internal conflicts from the high level to the low level, potentially reducing the size
of the CT at the cost of searching a larger configuration space.

Classic MA-CBS merges two agents (or meta-agents) when the accumulated number of conflicts between them exceeds a predefined threshold $B$. This threshold is selected empirically, and its best value may vary across domains and agent counts, making the merge policy sensitive to parameter tuning~\cite{tolpin2014justifying}. 

The merge-and-restart variant (MA-CBS/R)~\cite{boyarski2015icbs} discards the current CT after each merge and restarts the search with the updated partition of agents, thereby avoiding repeated merges of the same meta-agents across different CT branches. CBS* adopts merge-and-restart but replaces the conflict-count threshold with a parameter-free structural merging criterion based on recurring conflicts and repeated joint configurations.

\section{The CBS* Algorithm}
CBS* introduces two main extensions to CBS: (1) a structural merging criterion based on conflict
recurrence and joint configuration repetition, and (2) a complete two-phase joint low-level solver that transitions from time-expanded to timeless search. CBS* also incorporates bypassing and merge-and-restart to improve its practical performance. 

\subsection{High-Level Search of CBS*}
Algorithm~\ref{alg:cbs-star-high-level} presents the high-level search of CBS*. It retains the constraint-tree framework of CBS and uses meta-agents to jointly plan the paths of interacting agents. Each CT node $N$ contains:
\begin{itemize}
    \item $N.\mathcal{M}$ is the partition of the agents into meta-agents.
    \item $N.\mathcal{C}$ is the set of constraints accumulated along the path from the root to $N$.
    \item $N.\Pi$ is the set of joint paths, where each $\pi_m$ is an optimal joint path for meta-agent
    $m \in N.\mathcal{M}$ satisfying all applicable constraints in $N.\mathcal{C}$.
    \item $N.\mathrm{cost}$ is the cost of the current set of paths under the chosen objective.
    \item $N.\mathcal{H}$ is the conflict history, which records previously selected conflicts and their earliest split times along the CT branch, as detailed in the next subsection.
\end{itemize}

Initially, each agent forms a singleton meta-agent, and $\mathrm{LowLevelSearch}(m,\emptyset)$ computes an optimal path for each one (Lines~\ref{line:hl-root-search}--\ref{line:hl-root-add-path}). If any low-level search fails, the corresponding agent cannot reach its goal, so CBS* returns
\textsc{No-Solution} (Lines~\ref{line:hl-root-failure}--\ref{line:hl-root-no-solution}).

CBS* extracts CT nodes from OPEN in best-first order according to their cost (Line~\ref{line:hl-select-node}). If the current set of paths is conflict-free, CBS* returns an optimal solution. Otherwise,
CBS* selects the earliest conflict $\chi$ (Line~\ref{line:hl-conflict}).

CBS* first attempts to find a helpful bypass by invoking $\mathrm{ReplanAndBypass}(N,\chi)$ (Line~\ref{line:hl-bypass}). For each conflicting agent in turn, the procedure replans its meta-agent subject to the existing constraints and the corresponding split constraint. If the resulting path preserves
the meta-agent's cost and reduces the total number of conflicts, the procedure returns a modified node $N_b$ with the updated path but unchanged constraints, partition, and conflict history. This node is reinserted into OPEN ahead of other nodes of equal cost, and the search continues.

If neither replan yields a helpful bypass, the procedure returns \textsc{Fail} together with the set $\mathcal{F}$ of feasible children constructed from the computed paths and their respective split constraints. If $\mathcal{F}$ is empty, the current branch is pruned (Line~\ref{line:hl-prune-branch}).

Otherwise, CBS* invokes $\mathrm{DetectJointLoop}(N,\chi)$ (Line~\ref{line:hl-detect-loop}) and, if a joint loop is detected (Line~\ref{line:cbsstar-loop-detected}), merges the two involved meta-agents into a new meta-agent $m$ (Lines~\ref{line:hl-form-merge}--\ref{line:hl-apply-merge}). Following the merge-and-restart strategy, CBS* discards the current CT and computes an optimal unconstrained joint path by invoking $\mathrm{LowLevelSearch}(m,\emptyset)$ (Line~\ref{line:hl-merged-replan}).

If this joint search fails (Line~\ref{line:hl-merge-failure}), the agents in $m$ cannot reach their goals jointly, establishing that the entire MAPF instance is unsolvable (Line~\ref{line:hl-no-solution-global}). Otherwise, CBS* restarts the search by constructing a new root with the updated partition, empty constraints, and an empty conflict history. The optimal unconstrained paths of the unaffected meta-agents are retained from the previous root. The new root is inserted into OPEN (Line~\ref{line:hl-restart}), and the search continues.

If no joint loop is detected, CBS* updates the conflict histories of the feasible children in $\mathcal{F}$ (Line~\ref{line:hl-update-history}) and inserts them into OPEN. If OPEN becomes empty, CBS* returns \textsc{No-Solution}.

\begin{algorithm}[!ht]
\caption{High-Level Search of CBS*}
\label{alg:cbs-star-high-level}
{\small
\begin{algorithmic}[1]
\Require MAPF instance with agents $A = \{a_1, \dots, a_k\}$, graph $G$, starts $s_i$, and goals $g_i$
\Ensure An optimal solution, or \textsc{No-Solution}

\State $\mathrm{Root}.\mathcal{M} \gets \{\{a_1\}, \ldots, \{a_k\}\}$
\State $\mathrm{Root}.\mathcal{C} \gets \emptyset,\; \mathrm{Root}.\mathcal{H} \gets \emptyset,\; \mathrm{Root}.\Pi \gets \emptyset$

\ForAll{$m \in \mathrm{Root}.\mathcal{M}$} \Comment{Find optimal single-agent paths}
    \State $\pi_m \gets \mathrm{LowLevelSearch}(m,\emptyset)$ \label{line:hl-root-search}
    \If{$\pi_m = \textsc{Fail}$} \label{line:hl-root-failure}
        \State \Return \textsc{No-Solution} \label{line:hl-root-no-solution}
    \EndIf
    \State Add $\pi_m$ to $\mathrm{Root}.\Pi$ \label{line:hl-root-add-path}
\EndFor
\State Insert $\mathrm{Root}$ into OPEN

\While{OPEN is not empty}
    \State Remove a lowest-cost node $N$ from OPEN \label{line:hl-select-node}

    \State $\chi \gets \mathrm{FirstConflict}(N.\Pi)$ \label{line:hl-conflict}
    \If{$\chi = \emptyset$} \Comment{Optimal solution found}
        \State \Return $N.\Pi$
    \EndIf

    \State $(N_b,\mathcal{F}) \gets \mathrm{ReplanAndBypass}(N,\chi)$ \label{line:hl-bypass}
    \If{$N_b \neq \textsc{Fail}$} \Comment{Helpful bypass}
        \State Insert $N_b$ into OPEN, ahead of equal-cost nodes
        \State \textbf{continue}
    \EndIf
    \If{$\mathcal{F} = \emptyset$}
        \State \textbf{continue} \Comment{Prune the current branch} \label{line:hl-prune-branch}
    \EndIf

    \State $\mathcal{S} \gets \mathrm{DetectJointLoop}(N,\chi)$ \label{line:hl-detect-loop}

    \If{$\mathcal{S} \neq \emptyset$} \Comment{Merge and restart} \label{line:cbsstar-loop-detected}
        \State $m \gets \bigcup_{m' \in \mathcal{S}} m'$ \label{line:hl-form-merge}
        \State $\mathcal{M}' \gets (N.\mathcal{M}\setminus\mathcal{S})\cup\{m\}$ \Comment{Update the partition} \label{line:hl-apply-merge}
        \State Clear OPEN
        \State $\pi_m \gets \mathrm{LowLevelSearch}(m,\emptyset)$ \label{line:hl-merged-replan}
        \If{$\pi_m = \textsc{Fail}$} \label{line:hl-merge-failure}
            \State \Return \textsc{No-Solution} \Comment{Global infeasibility} \label{line:hl-no-solution-global}
        \EndIf

        \State $R \gets$ copy of $\mathrm{Root}$ \Comment{Reuse unconstrained paths}
        \State $R.\mathcal{M} \gets \mathcal{M}'$
        \State Replace the paths of $\mathcal{S}$ in $R.\Pi$ with $\pi_m$ \label{line:hl-update-merged-path}
        \State $R.\mathcal{C} \gets \emptyset$,\; $R.\mathcal{H} \gets \emptyset$       
        \State $\mathrm{Root} \gets R$
        \State Insert $\mathrm{Root}$ into OPEN \label{line:hl-restart}
    \Else
        \ForAll{$N_a \in \mathcal{F}$} \Comment{Standard CBS split}
            \State $N_a.\mathcal{H} \gets \mathrm{UpdateHistory}(N.\mathcal{H},\chi)$ \label{line:hl-update-history}
            \State Insert $N_a$ into OPEN
        \EndFor
    \EndIf
\EndWhile

\State \Return \textsc{No-Solution}
\end{algorithmic}
}
\end{algorithm}

\subsection{Detecting Persistent Interactions}
Algorithm~\ref{alg:detect-joint-loop} presents the joint-loop detection mechanism of CBS*. Let $a_i$ and $a_j$ be the individual agents involved in the selected conflict $\chi$, and let $m_i$ and $m_j$ be their respective meta-agents (possibly singletons). The merging criterion combines two conditions:

\begin{itemize}
    \item \emph{Conflict recurrence}: A conflict between $a_i$ and $a_j$ at the same vertex or involving the same respective edge traversals was previously selected for splitting at an ancestor CT node and now recurs at a later time.

    \item \emph{Joint configuration repetition}: Within the current paths $N.\Pi$, the combined configuration of $m_i$ and $m_j$ repeats at two distinct time steps within the interval between the earlier split time and the current conflict.
\end{itemize}

Conflict recurrence alone may reflect a temporary delay that can be resolved by further splitting, whereas joint configuration repetition alone may arise from waiting or detours unrelated to the selected conflict. By combining the two conditions, CBS* identifies interactions in which postponing a conflict is accompanied by a repeated joint configuration of the involved meta-agents. This suggests that further splitting may continue to postpone the conflict rather than resolve the underlying interaction, motivating joint planning.

Let $\mathrm{sig}(\chi)$ denote the \emph{spatial signature} of a conflict $\chi$, consisting of the two conflicting agents and either the conflicting vertex or their respective directed edge traversals, independently of the conflict time.

Each CT node $N$ maintains a conflict history $N.\mathcal{H}$ that maps spatial signatures to their earliest split times along the CT branch. When a conflict $\chi$ at time $t$ is
selected for splitting, $\mathrm{UpdateHistory}$ sets
\[
    \mathcal{H}(\mathrm{sig}(\chi)) \gets \min\{\mathcal{H}(\mathrm{sig}(\chi)),t\},
\]
where an unrecorded signature has a default value of $\infty$.

Given a conflict $\chi$ at time $t$, the joint-loop detection procedure retrieves its earliest recorded time $\tau = N.\mathcal{H}(\mathrm{sig}(\chi))$. If $\tau < t$, it checks for repeated joint configurations of $m_i$ and $m_j$ within $[\tau,t_{\max}]$, where $t_{\max} = t-1$ for a vertex
conflict and $t_{\max} = t$ for an edge-swap conflict. Here, $\mathrm{loc}(m,s)$ denotes the configuration of meta-agent $m$ at time $s$.

\begin{algorithm}[!ht]
\caption{$\mathrm{DetectJointLoop}(N,\chi)$}
\label{alg:detect-joint-loop}
{\small
\begin{algorithmic}[1]
\Require CT node $N$ and its earliest conflict $\chi$ at time $t$
\Ensure Meta-agents involved in a joint loop, or $\emptyset$

\State $\tau \gets N.\mathcal{H}(\mathrm{sig}(\chi))$ \label{line:jl-history}

\If{$\tau \geq t$} \label{line:jl-recurring}
    \State \Return $\emptyset$ \label{line:jl-no-recurrence}
\EndIf

\State $m_i,m_j \gets$ meta-agents containing the conflicting agents

\If{$\chi$ is a vertex conflict}
    \State $t_{\max} \gets t-1$
\Else
    \State $t_{\max} \gets t$
\EndIf

\State $\mathcal{Q} \gets \emptyset$ \label{line:jl-init-seen}
\For{$s=\tau,\ldots,t_{\max}$}
    \State $q \gets (\mathrm{loc}(m_i,s),\mathrm{loc}(m_j,s))$
    \If{$q \in \mathcal{Q}$}
        \State \Return $\{m_i,m_j\}$ \label{line:jl-return-loop}
    \EndIf
    \State $\mathcal{Q} \gets \mathcal{Q}\cup\{q\}$
    \label{line:jl-add-seen}
\EndFor

\State \Return $\emptyset$
\end{algorithmic}
}
\end{algorithm}

\subsection{Low-Level Search of CBS*}
Algorithm~\ref{alg:cbs-star-low-level} computes an optimal joint path for a meta-agent $m$ under the constraint set $\mathcal{C}$, returning \textsc{Fail} when no feasible path exists. To guarantee termination under time-indexed constraints, the search uses two phases:
\begin{enumerate}
    \item \textbf{Time-expanded search.} While constraints relevant to $m$ remain, states are represented as $(q,t)$, where $q$ is a joint configuration of $m$ and $t$ is the current time (Line~\ref{line:ll-state}). From each state $(q,t)$, the successor function generates feasible joint configurations at time $t+1$, excluding moves that violate CBS constraints or create conflicts among agents in $m$ (Lines~\ref{line:ll-valid-successors}--\ref{line:ll-insert-successor}). The same configuration reached at different times is treated as distinct because constraint validity depends on time. For example, satisfying a constraint may require a meta-agent to leave a joint configuration and return to it later.

    If all agents in $m$ reach their goals and can remain there without violating any future constraints, the current path is returned immediately (Lines~\ref{line:ll-terminal-test}--\ref{line:ll-terminal-return}). 

    \item \textbf{Timeless search.} Once no future constraint applies to $m$ (Line~\ref{line:ll-future-constraint}), time is dropped from the state representation, and the algorithm searches the finite joint configuration graph using $\mathrm{ShortestPathNoTime}$ (Line~\ref{line:ll-timeless-search}). This allows repeated configurations to be recognized as duplicate states, preventing indefinite exploration of cycles. If an optimal suffix is found, it is concatenated with the time-expanded prefix to form a complete path, which is retained as the incumbent if it improves upon the best path found so far (Lines~\ref{line:ll-suffix-found}--\ref{line:ll-incumbent-update}). The search then continues with the remaining nodes in OPEN.
\end{enumerate}

The incumbent is returned once its cost is no greater than the minimum $f$-value in OPEN
(Lines~\ref{line:ll-incumbent-test}--\ref{line:ll-incumbent-return}). If OPEN is exhausted, the algorithm returns the incumbent if one exists, or \textsc{Fail} otherwise (Line~\ref{line:end}).

Our implementation uses A* in both search phases, with $f(n) = g(n) + h(n)$, where $g(n)$ is the accumulated path cost and $h(n)$ is the admissible sum-of-individual-costs (SIC)
heuristic~\cite{sharon2013increasing}, computed by summing the agents' individual shortest-path distances to their goals while ignoring conflicts and CBS constraints. Either search phase may use alternative search methods that preserve completeness and optimality. 

\begin{algorithm}[!ht]
\caption{$\mathrm{LowLevelSearch}(m,\mathcal{C})$}
\label{alg:cbs-star-low-level}
{\small
\begin{algorithmic}[1]
\Require Meta-agent $m$ and a set of constraints $\mathcal{C}$
\Ensure An optimal path for $m$, or \textsc{Fail}

\State $q_{\mathrm{start}} \gets$ joint start configuration of $m$
\State $q_{\mathrm{goal}} \gets$ joint goal configuration of $m$

\If{$q_{\mathrm{start}}$ violates a vertex constraint applicable to $m$ at time $0$}
    \State \Return \textsc{Fail}
\EndIf

\State $\text{OPEN} \gets \{(q_{\mathrm{start}}, 0)\}$
\State $\pi_{\mathrm{best}} \gets \textsc{Fail}$, $c_{\mathrm{best}} \gets \infty$

\While{$\text{OPEN} \neq \emptyset$}
    \State Remove a lowest-$f$ node $n$ from OPEN

    \If {$c_{\mathrm{best}} \leq f(n)$} \label{line:ll-incumbent-test}
        \State \Return $\pi_{\mathrm{best}}$ \Comment{The incumbent is optimal} \label{line:ll-incumbent-return}
    \EndIf

    \State $(q, t) \gets \mathrm{state}(n)$ \label{line:ll-state}

    \If{$q = q_{\mathrm{goal}}$ \textbf{and} $\mathrm{SafeTerminal}(m,t,\mathcal{C})$} \label{line:ll-terminal-test}
        \State \Return path to $n$ \label{line:ll-terminal-return}
    \EndIf

    \If{\textbf{not} $\mathrm{HasFutureConstraint}(m, t, \mathcal{C})$} \label{line:ll-future-constraint}
        \State $\rho \gets \mathrm{ShortestPathNoTime}(q, q_{\mathrm{goal}}, m)$ \label{line:ll-timeless-search}

        \If{$\rho \neq \textsc{Fail}$}\label{line:ll-suffix-found}
            \State $\pi \gets$ path to $n$ concatenated with $\rho$ \label{line:ll-concatenate}
            \State $c \gets g(n) + \mathrm{cost}(\rho)$
            \If{$c < c_{\mathrm{best}}$}
                \State $(\pi_{\mathrm{best}}, c_{\mathrm{best}}) \gets(\pi, c)$ \label{line:ll-update-incumbent} \label{line:ll-incumbent-update}
            \EndIf
        \EndIf
        \State \textbf{continue}
    \EndIf

    \For{\text{each} $q' \in \mathrm{ValidSuccessors}(q, t, m, \mathcal{C})$} \label{line:ll-valid-successors}
        \State Insert or update $(q', t+1)$ in OPEN \label{line:ll-insert-successor}
    \EndFor
\EndWhile

\State \Return $\pi_{\mathrm{best}}$ \label{line:end} \Comment{\textsc{Fail} if no incumbent was found}
\end{algorithmic}
}
\end{algorithm}

Consider again the unsolvable swap instance in Figure~\ref{fig:cbs_infinite_loop_example}. Up to node $N_2$, CBS* generates the same CT nodes as standard CBS. At $N_2$, the original edge-swap conflict recurs at time $1$, and the joint configuration $(u,v)$ appears at both times $0$ and $1$. Note that this repetition results solely from waiting, illustrating that a joint loop does not necessarily involve
movement. Since both merging conditions are satisfied and no helpful bypass exists, CBS* merges $a_1$ and $a_2$ into the meta-agent $m=\{a_1,a_2\}$ and replans them jointly without constraints. The joint search returns \textsc{Fail}, proving that the instance is unsolvable. CBS* therefore terminates at $N_2$ with \textsc{No-Solution}.

Appendices~\ref{app:high-level} and~\ref{app:low-level-search} specify the auxiliary procedures and low-level search, and Appendix~\ref{app:implementation} provides implementation details.

\section{Theoretical Analysis}
We now establish the completeness and optimality of CBS*. Proof sketches are presented below, with complete proofs provided in Appendix~\ref{app:proofs}. We begin with the following lemma:

\begin{lemma}\label{lem:infinite-branch-loop}
CBS* cannot generate an infinite CT branch along which the meta-agent partition remains fixed.
\end{lemma}

\begin{proof}[Proof (sketch)]
Suppose that such an infinite branch exists. It must contain infinitely many conflict splits, since only
finitely many consecutive bypasses are possible, as each bypass decreases the number of conflicts. 

Each split introduces a new constraint. Since only finitely many distinct constraints can be imposed within a bounded time interval, the conflict times must be unbounded. Furthermore, since the number of spatial conflict signatures is finite, some signature must recur at arbitrarily late time steps.

The earliest recorded time $\tau$ of this signature remains bounded, while its subsequent occurrence times grow unboundedly. Since the two involved meta-agents have finitely many possible joint configurations, a sufficiently long detection interval must contain a repeated joint configuration. At such a split node, both merging conditions are satisfied and no helpful bypass exists. CBS* must therefore perform a merge instead of splitting, contradicting the assumption that the partition remains fixed.
\end{proof}

\begin{theorem}
\label{thm:termination-unsolvable}
CBS* terminates on every MAPF instance. If no feasible solution exists, it returns \textsc{No-Solution}.
\end{theorem}

\begin{proof}[Proof (sketch)]
Every low-level search terminates because the time-expanded search is bounded by the constraint horizon and the timeless search space is finite. Moreover, at most $k-1$ merges can occur throughout the execution, since each merge strictly decreases the number of meta-agents.

Suppose that CBS* does not terminate. Since only finitely many merges can occur, the partition
eventually remains fixed indefinitely. Since the CT is finitely branching, it must contain an infinite branch, contradicting Lemma~\ref{lem:infinite-branch-loop}. Hence, CBS* terminates. If the instance is unsolvable, no conflict-free solution can be returned, so CBS* necessarily returns \textsc{No-Solution}.
\end{proof}

\begin{theorem}
\label{thm:optimality}
If a feasible solution exists, CBS* returns an optimal solution.
\end{theorem}

\begin{proof}[Proof (sketch)]
The cost of each CT node is a lower bound on the cost of any feasible solution satisfying its constraints. Conflict splitting preserves coverage of the feasible solution space, while bypassing preserves both the constraints and the node cost. Merging followed by restarting with empty constraints preserves all feasible
solutions to the original instance. Furthermore, branches are pruned only when their infeasibility has been established.

Consequently, within each search stage, until an optimal solution is found, OPEN contains a node compatible with an optimal solution whose cost does not exceed the optimal solution cost. Since CBS* expands nodes in best-first order and is guaranteed to terminate, it returns an optimal solution whenever one exists.
\end{proof}

\section{Empirical Evaluation}
We compare CBS* with CBS and four state-of-the-art complete MAPF solvers: LaCAM~\cite{okumura2023lacam} (lazy successor generation), LaCAM*~\cite{okumura2023improving} (anytime optimal search), EPEA*~\cite{goldenberg2014enhanced} (partial expansion), and ODrM*~\cite{ferner2013odrm} (operator decomposition with recursive M*).

All evaluated algorithms except LaCAM guarantee optimality upon successful termination. To ensure a fair comparison, both CBS and CBS* use bypassing and the same optimized single-agent solver. All experiments use the SOL objective and a 30-second time limit per instance. Experiments were conducted on a laptop with an Intel Core Ultra 7 255H processor and 32~GB of RAM.

\subsection{Unsolvable Instances}
\begin{figure}[!ht]
\centering
\includegraphics[width=1\columnwidth]{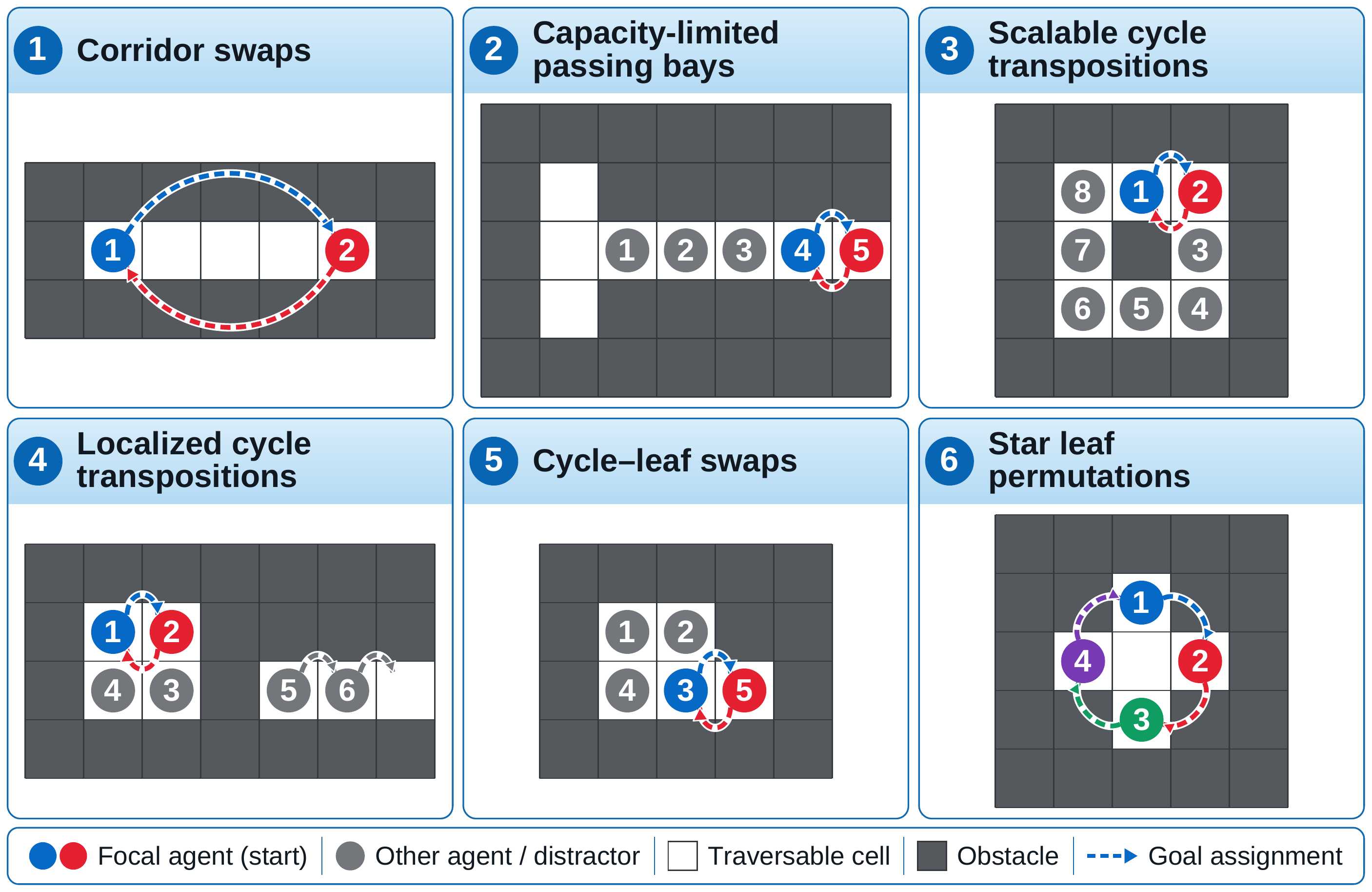}
\caption{Representative instances of the six unsolvable MAPF classes.}
\label{fig:unsolvable_instance_classes}
\end{figure}

Since the standard MovingAI benchmark contains no known unsolvable instances, we developed a generator for six classes of unsolvable instances, parameterized by grid size and number of agents $k$. These classes capture three sources of interaction-induced infeasibility: order and passing-capacity restrictions in narrow corridors, rotation-only motion on fully occupied cycles, and permutation restrictions in graphs with leaves.\footnote{Other unsolvable instances we examined exhibited variations or combinations of these three mechanisms. Developing a comprehensive classification of MAPF deadlocks is an interesting direction for future research.} Some classes contain a fixed unsolvable core with additional distractor agents, whereas in others the core grows with $k$. We describe the six classes below, with representative
instances shown in Figure~\ref{fig:unsolvable_instance_classes}:
\begin{itemize}
    \item \textbf{Corridor swaps.} Two agents must exchange positions in a one-cell-wide corridor; the remaining $k-2$ agents are isolated distractors.

    \item \textbf{Capacity-limited passing bays.} Five agents occupy a dead-end corridor connected to a three-vertex passing bay. The two agents farthest from the bay must exchange positions, but the limited capacity of the bay prevents them from reversing their relative order. The remaining $k-5$ agents are isolated distractors.

    \item \textbf{Scalable cycle transpositions.} Agents fully occupy a cycle, and two adjacent agents must exchange positions, while all other agents have their start vertices as their goals. Since grid cycles have even length, for odd $k$, one agent is placed as an isolated distractor.

    \item \textbf{Localized cycle transpositions.} Four agents form an unsolvable fully occupied cycle, while the remaining $k-4$ agents are mobile distractors on disconnected paths.

    \item \textbf{Cycle--leaf swaps.} Five agents fully occupy a cycle with an attached leaf, and the two agents at the endpoints of the connecting edge must exchange positions. The remaining $k-5$ agents are mobile distractors on a disconnected path.

    \item \textbf{Star leaf permutations.} Four agents occupy the leaves of a star with an empty center and must realize a nontrivial permutation. The other $k-4$ agents are isolated distractors.
\end{itemize}

\begin{figure}[!ht]
\centering
\includegraphics[width=1\columnwidth]{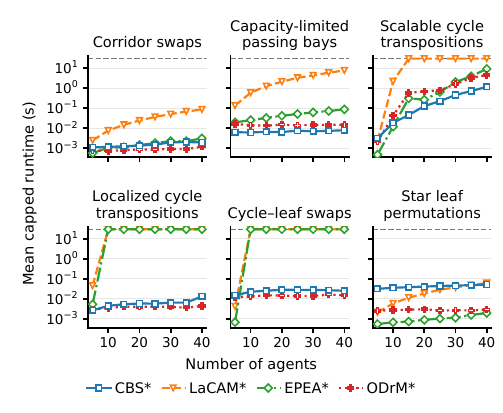}
\caption{Mean capped runtime (log scale) by agent count for the six unsolvable classes, averaged over 20 instances per configuration. Timeouts are capped at 30 seconds (dashed line).}
\label{fig:unsolvable_instances_results}
\end{figure}

\begin{figure*}[!ht]
\centering
\includegraphics[width=\textwidth]{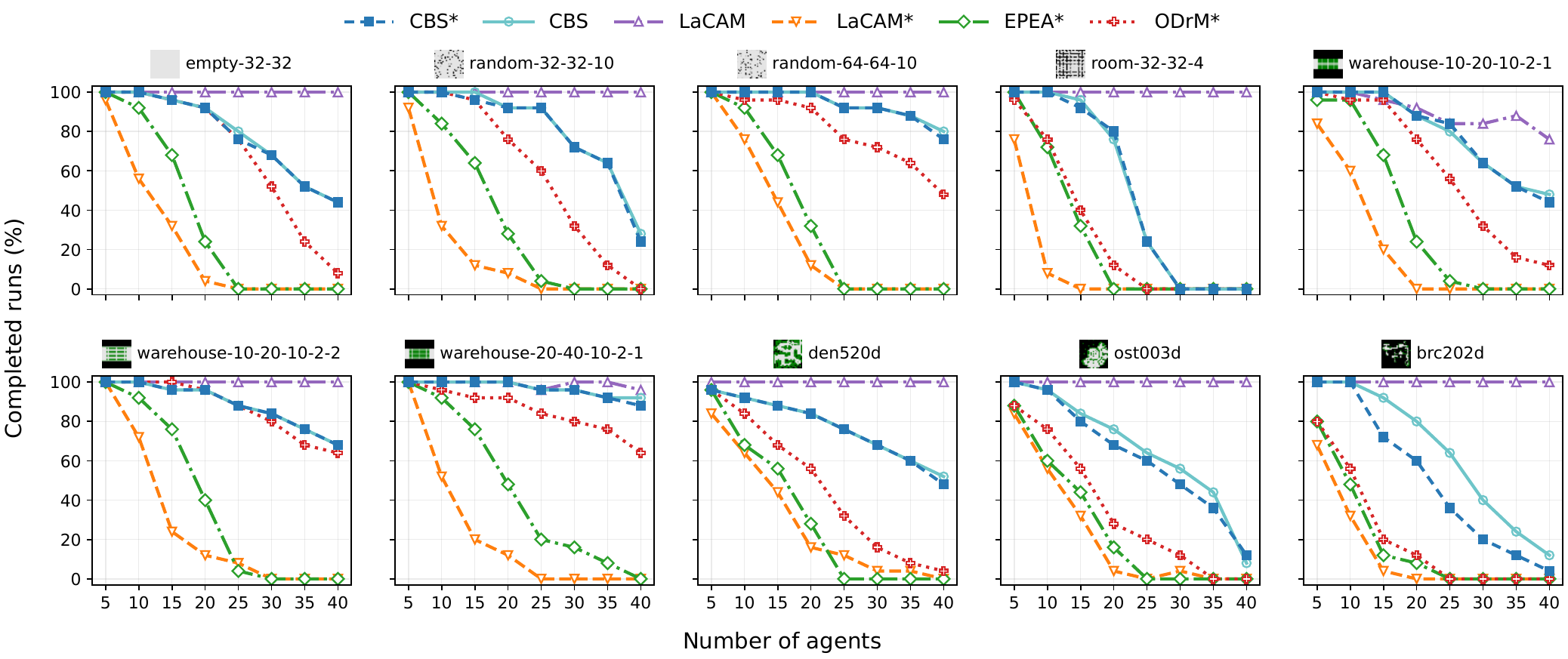}
\caption{Completion rates within the 30-second time limit as a function of the number of agents on ten MovingAI maps, aggregated over 25 instances per configuration.}
\label{fig:movingai_completed_runs}
\end{figure*}

For each class, we generate 20 randomized instances on a $10 \times 10$ grid for each $k = 5, 10, \ldots, 40$, yielding a total of 960 instances. Each instance contains a class-specific unsolvable core, with randomized placement and orientation where applicable. When the core contains fewer than $k$ agents, the remaining agents are placed in isolated free cells or on disconnected paths
so that they cannot interfere with the core deadlock. All unused grid cells are obstacles.

Figure~\ref{fig:unsolvable_instances_results} shows the mean capped runtime of the evaluated algorithms, excluding CBS, which timed out on every instance, and LaCAM, whose performance closely matched that of LaCAM*.

Both CBS* and ODrM* successfully detected unsolvability in all 960 instances within the time limit, whereas EPEA* and LaCAM* timed out on 280 and 400 instances, respectively. CBS* achieved the lowest overall mean capped runtime (0.071 seconds), outperforming ODrM* by a factor of 3.46. Across all instances, no meta-agent exceeded five agents, demonstrating the ability of CBS* to establish global infeasibility by identifying small infeasible subsets.

\subsection{Solvable Benchmarks}\label{sec:solvable-benchmarks}
We evaluate all six algorithms on ten maps from the MovingAI MAPF benchmark suite~\cite{stern2019multi}, covering empty grids, random obstacle fields, room layouts, structured warehouses, and irregular game maps. For each map, we use all 25 random scenarios and select the first $k$ start--goal pairs for $k = 5, 10, \ldots, 40$, yielding a total of 2,000 instances. Figure~\ref{fig:movingai_completed_runs} shows completion rates across maps and agent counts, while Table~\ref{tab:solvable_benchmark_summary} summarizes overall completion rates and mean capped runtimes. For LaCAM*, completion requires establishing optimality within the time limit. Incomplete runs are assigned the 30-second cutoff. Detailed runtime plots appear in Appendix~\ref{app:additional-results}.

\begin{table}[!ht]
\centering
\begin{tabular}{lrr}
\toprule
Algorithm & Completion (\%) & Runtime (s) \\
\midrule
CBS     & 77.50 & 7.39  \\
CBS*    & 75.50 & 7.95  \\
LaCAM   & 98.90 & 0.48  \\
LaCAM*  & 21.55 & 23.58 \\
EPEA*   & 32.80 & 20.65 \\
ODrM*   & 57.10 & 13.37 \\
\bottomrule
\end{tabular}
\caption{Overall completion rate and mean capped runtime across the 2,000 solvable benchmark instances.}
\label{tab:solvable_benchmark_summary}
\end{table}

CBS* outperformed all other complete and optimal algorithms on every evaluated map in both completion rate and mean capped runtime. Overall, CBS* completed 75.5\% of the instances, compared with 57.1\% for the next-best algorithm, ODrM*, while reducing the mean capped runtime by 40.5\%. The advantage of CBS* generally increased with the number of agents. At 40 agents, CBS* completed 40.8\% of the instances, more than twice the completion rate of ODrM* (20.0\%), while neither LaCAM* nor EPEA* completed any instance.

Remarkably, despite its completeness guarantee, CBS* closely matched the performance of standard CBS, with an overall completion rate only 2 percentage points lower and a mean capped runtime only 7.6\% higher. 

CBS* triggered merging on only 379 instances (19\%), with no meta-agent exceeding four agents. Without merging, CBS and CBS* achieved virtually identical mean capped runtimes (5.25 seconds each), indicating negligible overhead from the structural merging criterion. On instances involving merging, CBS* was
slower on average than CBS (19.52 vs.\ 16.57 seconds), but still substantially outperformed ODrM* in completion rate (40.4\% vs.\ 6.9\%).

Nevertheless, merging can also substantially accelerate the search. Among the 147 instances involving merging completed by both CBS and CBS*, CBS* was faster on 50 instances, with speedups of up to $39.6\times$. On a 20-agent instance of \texttt{warehouse-10-20-10-2-1}, CBS* reduced CT node expansions from 18,365 to 18. Moreover, CBS* solved six instances on which CBS timed out, including a 25-agent instance of the same map solved under 0.5 seconds.

Regarding solution quality, all optimal algorithms agreed on solution costs whenever they completed the same instance. Across the 1,574 instances with both a LaCAM solution and an optimal reference cost, LaCAM's solutions were on average 2.34\% above optimal. The largest observed relative cost gap was 56.16\%, on \texttt{warehouse-10-20-10-2-1} with five agents. In general, the gap was strongly map-dependent and tended to increase with the number of agents.

Despite guaranteeing optimality, CBS* was faster than LaCAM on 399 instances completed by both algorithms, achieving speedups of at least $2\times$ on 59 instances and up to $207.3\times$. Moreover, CBS* found optimal solutions on 16 instances on which LaCAM timed out.

\section{Conclusions and Future Work}
We introduced CBS*, a complete and optimal extension of CBS that identifies persistent interactions between agents and selectively merges them using a parameter-free structural criterion. Complete joint replanning allows CBS* to resolve recurring interactions or establish infeasibility. We proved that CBS* guarantees termination on all instances while preserving optimality. Empirically, CBS* detected unsolvability in every tested unsolvable instance, substantially outperformed all other evaluated complete and optimal solvers on solvable benchmarks, and closely matched the performance of CBS. 

Future work includes combining the structural merging criterion of CBS* with the conflict-count-based criterion of MA-CBS, incorporating additional CBS enhancements such as conflict prioritization and high-level heuristics, and extending CBS* to other MAPF variants, such as continuous-time and lifelong MAPF.

\bibliography{aaai2027}

@article{andreychuk2022multi,
  title={Multi-Agent Pathfinding with Continuous Time},
  author={Andreychuk, Anton and Yakovlev, Konstantin and Surynek, Pavel and Atzmon, Dor and Stern, Roni},
  journal={Artificial Intelligence},
  volume={305},
  pages={103662},
  year={2022},
  publisher={Elsevier}
}

@inproceedings{barer2014suboptimal,
  title={Suboptimal Variants of the Conflict-Based Search Algorithm for the Multi-Agent Pathfinding Problem},
  author={Barer, Max and Sharon, Guni and Stern, Roni and Felner, Ariel},
  booktitle={Proceedings of the Seventh Annual Symposium on Combinatorial Search},
  pages={19--27},
  year={2014}
}

@inproceedings{boyarski2015icbs,
  title={{ICBS}: Improved Conflict-Based Search Algorithm for Multi-Agent Pathfinding},
  author={Boyarski, Eli and Felner, Ariel and Stern, Roni and Sharon, Guni and Tolpin, David and Betzalel, Oded and Shimony, Eyal},
  booktitle={Proceedings of the Twenty-Fourth International Joint Conference on Artificial Intelligence},
  pages={740--746},
  year={2015}
}

@inproceedings{chan2023greedy,
  title={Greedy Priority-Based Search for Suboptimal Multi-Agent Path Finding},
  author={Chan, Shao-Hung and Stern, Roni and Felner, Ariel and Koenig, Sven},
  booktitle={Proceedings of the Sixteenth International Symposium on Combinatorial Search},
  pages={11--19},
  year={2023}
}

@inproceedings{felner2018adding,
  title={Adding Heuristics to Conflict-Based Search for Multi-Agent Path Finding},
  author={Felner, Ariel and Li, Jiaoyang and Boyarski, Eli and Ma, Hang and Cohen, Liron and Kumar, T. K. Satish and Koenig, Sven},
  booktitle={Proceedings of the Twenty-Eighth International Conference on Automated Planning and Scheduling},
  pages={83--87},
  year={2018}
}

@inproceedings{felner2026blue,
  title={Multi-Agent Path Finding with Unassigned Agents ({MAPFUA})},
  author={Felner, Ariel and Stern, Roni},
  booktitle={Proceedings of the Fortieth AAAI Conference on Artificial Intelligence},
  pages={39691--39698},
  year={2026}
}

@inproceedings{ferner2013odrm,
  title={{ODrM*}: Optimal Multirobot Path Planning in Low-Dimensional Search Spaces},
  author={Ferner, Cornelia and Wagner, Glenn and Choset, Howie},
  booktitle={Proceedings of the 2013 IEEE International Conference on Robotics and Automation (ICRA)},
  pages={3854--3859},
  year={2013}
}

@article{goldenberg2014enhanced,
  title={Enhanced Partial Expansion {A*}},
  author={Goldenberg, Meir and Felner, Ariel and Stern, Roni and Sharon, Guni and Sturtevant, Nathan R. and Holte, Robert C. and Schaeffer, Jonathan},
  journal={Journal of Artificial Intelligence Research},
  volume={50},
  pages={141--187},
  year={2014}
}

@inproceedings{honig2018conflict,
  title={Conflict-Based Search with Optimal Task Assignment},
  author={H{\"o}nig, Wolfgang and Kiesel, Scott and Tinka, Andrew and Durham, Joseph and Ayanian, Nora},
  booktitle={Proceedings of the Seventeenth International Joint Conference on Autonomous Agents and Multiagent Systems},
  pages={757--765},
  year={2018}
}

@inproceedings{li2019disjoint,
  title={Disjoint Splitting for Multi-Agent Path Finding with Conflict-Based Search},
  author={Li, Jiaoyang and Harabor, Daniel and Stuckey, Peter J. and Felner, Ariel and Ma, Hang and Koenig, Sven},
  booktitle={Proceedings of the Twenty-Ninth International Conference on Automated Planning and Scheduling},
  pages={279--283},
  year={2019}
}

@inproceedings{li2019multi,
  title={Multi-Agent Path Finding for Large Agents},
  author={Li, Jiaoyang and Surynek, Pavel and Felner, Ariel and Ma, Hang and Kumar, T. K. Satish and Koenig, Sven},
  booktitle={Proceedings of the Thirty-Third AAAI Conference on Artificial Intelligence},
  volume={33},
  pages={7627--7634},
  year={2019}
}

@inproceedings{li2019symmetry,
  title={Symmetry-Breaking Constraints for Grid-Based Multi-Agent Path Finding},
  author={Li, Jiaoyang and Harabor, Daniel and Stuckey, Peter J. and Ma, Hang and Koenig, Sven},
  booktitle={Proceedings of the Thirty-Third AAAI Conference on Artificial Intelligence},
  pages={6087--6095},
  year={2019}
}

@inproceedings{li2021eecbs,
  title={{EECBS}: A Bounded-Suboptimal Search for Multi-Agent Path Finding},
  author={Li, Jiaoyang and Ruml, Wheeler and Koenig, Sven},
  booktitle={Proceedings of the Thirty-Fifth AAAI Conference on Artificial Intelligence},
  pages={12353--12362},
  year={2021}
}

@inproceedings{li2022mapflns2,
  title={{MAPF-LNS2}: Fast Repairing for Multi-Agent Path Finding via Large Neighborhood Search},
  author={Li, Jiaoyang and Chen, Zhe and Harabor, Daniel and Stuckey, Peter J. and Koenig, Sven},  
  booktitle={Proceedings of the Thirty-Sixth AAAI Conference on Artificial Intelligence},
  pages={10256--10265},
  year={2022}
}

@inproceedings{okumura2023lacam,
  title={{LaCAM}: Search-Based Algorithm for Quick Multi-Agent Pathfinding},
  author={Okumura, Keisuke},
  booktitle={Proceedings of the Thirty-Seventh AAAI Conference on Artificial Intelligence},
  pages={11655--11662},
  year={2023}
}

@inproceedings{okumura2023improving,
  title={Improving {LaCAM} for Scalable Eventually Optimal Multi-Agent Pathfinding},
  author={Okumura, Keisuke},
  booktitle={Proceedings of the Thirty-Second International Joint Conference on Artificial Intelligence},
  pages={243--251},
  year={2023}
}

@inproceedings{sharon2012conflict,
  title={Conflict-Based Search for Optimal Multi-Agent Path Finding},
  author={Sharon, Guni and Stern, Roni and Felner, Ariel and Sturtevant, Nathan R.},
  booktitle={Proceedings of the Twenty-Sixth AAAI Conference on Artificial Intelligence},
  pages={563--569},
  year={2012}
}

@inproceedings{sharon2012meta,
  title={Meta-agent conflict-based search for optimal multi-agent path finding},
  author={Sharon, Guni and Stern, Roni and Felner, Ariel and Sturtevant, Nathan R.},
  booktitle={Proceedings of the Fifth Annual Symposium on Combinatorial Search},
  pages={97--104},
  year={2012}
}

@article{sharon2013increasing,
  title={The Increasing Cost Tree Search for Optimal Multi-Agent Pathfinding},
  author={Sharon, Guni and Stern, Roni and Goldenberg, Meir and Felner, Ariel},
  journal={Artificial Intelligence},
  volume={195},
  pages={470--495},
  year={2013}
}

@article{sharon2015conflict,
  title={Conflict-based search for optimal multi-agent pathfinding},
  author={Sharon, Guni and Stern, Roni and Felner, Ariel and Sturtevant, Nathan R.},
  journal={Artificial Intelligence},
  volume={219},
  pages={40--66},
  year={2015},
  publisher={Elsevier}
}

@inproceedings{silver2005cooperative,
  title={Cooperative pathfinding},
  author={Silver, David},
  booktitle={Proceedings of the First AAAI Conference on Artificial Intelligence and Interactive Digital Entertainment},
  pages={117--122},
  year={2005}
}

@inproceedings{standley2010finding,
  title={Finding Optimal Solutions to Cooperative Pathfinding Problems},
  author={Standley, Trevor},
  booktitle={Proceedings of the Twenty-Fourth AAAI Conference on Artificial Intelligence},
  pages={173--178},
  year={2010}
}

@inproceedings{stern2019multi,
  title={Multi-Agent Pathfinding: Definitions, Variants, and Benchmarks},
  author={Stern, Roni and Sturtevant, Nathan R. and Felner, Ariel and Koenig, Sven and Ma, Hang and Walker, Thayne T. and Li, Jiaoyang and Atzmon, Dor and Cohen, Liron and Kumar, T. K. Satish and Bart{\'{a}}k, Roman and Boyarski, Eli},
  booktitle={Proceedings of the Twelfth International Symposium on Combinatorial Search},
  pages={151--158},
  year={2019}
}

@article{tolpin2014justifying,
  title={Justifying and Improving Meta-Agent Conflict-Based Search},
  author={Tolpin, David},
  journal={arXiv preprint arXiv:1410.6519},
  year={2014}
}

@article{wagner2015subdimensional,
  title={Subdimensional Expansion for Multirobot Path Planning},
  author={Wagner, Glenn and Choset, Howie},
  journal={Artificial Intelligence},
  volume={219},
  pages={1--24},
  year={2015}
}

@article{walker2024completeness,
  title={On the Completeness of Conflict-Based Search: Temporally-Relative Duplicate Pruning},
  author={Walker, Thayne T. and Sturtevant, Nathan R.},
  journal={arXiv preprint arXiv:2408.09028},
  year={2024}
}

@inproceedings{yan2024multi,
  title={Multi-Agent Path Finding for Cooperative Autonomous Driving},
  author={Yan, Zhongxia and Zheng, Han and Wu, Cathy},
  booktitle={Proceedings of the 2024 IEEE International Conference on Robotics and Automation},
  pages={12361--12367},
  year={2024}
}

@inproceedings{yan2025multi,
  title={Multi-Agent Motion Planning for Differential Drive Robots Through Stationary State Search},
  author={Yan, Jingtian and Li, Jiaoyang},
  booktitle={Proceedings of the Thirty-Ninth AAAI Conference on Artificial Intelligence},
  pages={23360--23368},
  year={2025}
}

@article{yang2026multi,
  title={A multi-agent reinforcement learning approach to autonomous aircraft taxiing with taxiing time,
         fuel consumption, and emission optimization},
  author={Yang, Guang and Cheng, Hua and Zhang, Yaping and Zhang, Wei and Fu, Chuanyun and Lian, Guan},
  journal={Energy},
  pages={140138},
  year={2026}
}

@inproceedings{zhang2023multi,
  title={Multi-Robot Coordination and Layout Design for Automated Warehousing},
  author={Zhang, Yulun and Fontaine, Matthew C. and Bhatt, Varun and Nikolaidis, Stefanos and Li, Jiaoyang},
  booktitle={Proceedings of the Thirty-Second International Joint Conference on Artificial Intelligence},
  pages={5503--5511},
  year={2023}
}

\clearpage
\appendix

\section*{Appendices}
The following appendices specify the auxiliary procedures of CBS*, provide complete proofs of its theoretical guarantees and an analysis of its running time, describe objective-specific adaptations and implementation details, discuss the termination argument of temporally-relative duplicate pruning (TRDP), and present additional experimental results. We describe the global merge-and-restart configuration of CBS* used in our evaluation.

\section{Auxiliary High-Level Procedures}\label{app:high-level}
\subsection{Conflict Selection and History}
Let $\mathcal{M}$ be the current partition of the agents, and let $\Pi$ contain an internally collision-free path for each meta-agent in $\mathcal{M}$. We interpret every path as extended indefinitely by waiting at the goal configuration. Consequently, a conflict between two agents in $\Pi$ must involve two distinct meta-agents.

The procedure $\mathrm{FirstConflict}(\Pi)$ scans time steps in increasing order. At each time step $t$, it checks vertex conflicts before checking edge-swap conflicts on the interval $[t,t+1]$. Within each conflict type, ties are broken lexicographically by the pair of agent IDs. Vertex occupancy and directed edge traversals are indexed by hash tables, allowing the earliest conflict to be identified without explicitly comparing all pairs of agents. Because the goal vertices are distinct, it is sufficient to scan through the last explicit time step of the paths in $\Pi$.

For agents $a_i,a_j$ with $i<j$, the spatial signature of a vertex conflict at $v$ is $(\text{vertex},i,j,v)$. For an edge-swap conflict, its signature is $(\text{edge},(i,u_i,v_i),(j,u_j,v_j))$, where $(u_i,v_i)$ and $(u_j,v_j)$ are the respective directed traversals. Thus, the signature retains the identities of the individual agents and the spatial information of the conflict, but not its time. Canonical ordering of the agents ensures that exchanging their order in the conflict representation does not change the signature.

The history $N.\mathcal{H}$ of a CT node $N$ stores the minimum selected split time for each spatial signature along the current CT branch. An absent entry has value $\infty$. When the conflict $\chi$ at time $t$ is resolved by an ordinary CBS split, each feasible child inherits the parent's history with the following update:
\[
  \mathcal{H}(\mathrm{sig}(\chi)) \gets
  \min\{\mathcal{H}(\mathrm{sig}(\chi)),t\}.
\]
The history is not updated by bypasses or by merely examining a conflict. Histories from different branches are not combined. After a merge-and-restart operation, the new root has an empty history.

\subsection{Joint-Loop Detection}
Algorithm~\ref{alg:detect-joint-loop} examines only the two meta-agents $m_i,m_j$ containing the agents involved in the selected earliest conflict $\chi$. Let $t$ be its time and $\tau=N.\mathcal{H}(\mathrm{sig}(\chi))$. If $\tau\geq t$, the recurrence condition is not satisfied. Otherwise, define
\[
 t_{\max}=\begin{cases}
 t-1 & \text{for a vertex conflict},\\
 t & \text{for an edge-swap conflict}.
 \end{cases}
\]
For every $s\in[\tau,t_{\max}]$, the procedure constructs the combined configuration
\[
 Q_s=(\mathrm{loc}(m_i,s),\mathrm{loc}(m_j,s)).
\]
These configurations are obtained from the \emph{current} paths in $N.\Pi$, not from paths stored at earlier CT nodes. A hash set records the configurations encountered during the scan. If $Q_s$ is already in the set, the procedure returns $\{m_i,m_j\}$; otherwise, it inserts $Q_s$ and continues. If no repetition exists, it returns $\emptyset$. An interval containing fewer than two time steps cannot contain a repetition.

Both moving and waiting repetitions qualify. In particular, excluding repetitions caused solely by waiting would miss the motivating two-agent swap in Figure~\ref{fig:swap_conflict}. Keeping the minimum historical split time is important for the termination proof: a recurring signature at increasingly late times eventually produces a detection interval exceeding the number of possible combined configurations.

\subsection{Replanning and Bypassing}\label{app:bypass}
CBS* uses the helpful-bypass principle of \citet{boyarski2015icbs} before performing a merge or a standard conflict split. Algorithm~\ref{alg:replan-and-bypass} presents the $\mathrm{ReplanAndBypass}$ procedure invoked in Algorithm~\ref{alg:cbs-star-high-level}.

Let $F(\Pi)$ denote the total number of pairwise conflict events in the set of paths $\Pi$, including vertex and edge-swap conflicts at each time step. For example, three agents occupying the same vertex at the same time contribute three vertex conflicts. Paths are extended by waiting at their goals, as in ordinary conflict detection.

For each of the two agents involved in the selected conflict $\chi$, the procedure generates the corresponding standard CBS constraint $c$ and invokes the low-level search for the meta-agent $m$ containing that agent under the augmented constraint set $N.\mathcal{C}\cup\{c\}$. If the search fails, the corresponding child is infeasible. Otherwise, the procedure constructs a candidate node $N'$ by replacing the current path of $m$ with the newly computed path.

A helpful bypass is accepted if the replacement path preserves the cost of the meta-agent and strictly decreases the total number of conflicts. In this case, the procedure returns the modified node without adding the trial constraint. Consequently, the bypass node represents the same constraint region as the
original node, preserves its cost, and retains its partition and conflict history. The first helpful bypass is accepted, without examining the remaining candidate.

If the candidate does not provide a helpful bypass, the trial constraint is added to it, and the resulting child is stored in the set $\mathcal{F}$ of feasible children. If neither replan yields a helpful bypass, the procedure returns \textsc{Fail} together with $\mathcal{F}$.

\begin{algorithm}[!ht]
\caption{$\mathrm{ReplanAndBypass}(N,\chi)$}
\label{alg:replan-and-bypass}
{\small
\begin{algorithmic}[1]
\Require CT node $N$ and selected conflict $\chi$
\Ensure Bypass node and $\emptyset$, or \textsc{Fail}
and feasible split children

\State $b \gets F(N.\Pi)$,\; $\mathcal{F} \gets \emptyset$

\ForAll{agents $a$ involved in $\chi$}
    \State $c \gets$ standard CBS constraint for $a$ and $\chi$
    \State $m \gets$ meta-agent containing $a$
    \State $\mathcal{C}' \gets N.\mathcal{C}\cup\{c\}$
    \State $\pi' \gets \mathrm{LowLevelSearch}(m,\mathcal{C}')$
    \If{$\pi' = \textsc{Fail}$}
        \State \textbf{continue} \Comment{Infeasible child}
    \EndIf

    \State $N' \gets$ copy of $N$
    \State Replace $\pi_m$ in $N'.\Pi$ with $\pi'$

    \If{$\mathrm{cost}(\pi')=\mathrm{cost}(\pi_m)$}
        \If{$F(N'.\Pi)<b$} \Comment{Helpful bypass}
            \State \Return $(N',\emptyset)$
        \EndIf
    \EndIf

    \State $N'.\mathcal{C} \gets \mathcal{C}'$
    \State $\mathcal{F} \gets \mathcal{F}\cup\{N'\}$
        \Comment{Retain feasible child}
\EndFor

\State \Return $(\textsc{Fail},\mathcal{F})$
\end{algorithmic}
}
\end{algorithm}

If $\mathcal{F}$ is empty and no helpful bypass is found, the constraint region represented by $N$ is infeasible, since every collision-free solution satisfying $N.\mathcal{C}$ must satisfy at least one of the two split constraints. The current CT branch can therefore be safely pruned.

Otherwise, CBS* invokes the joint-loop detection procedure. If a joint loop is detected, merging takes precedence over the ordinary conflict split, and the candidate children are discarded. If no joint loop is detected, the feasible children are inserted into OPEN after updating their conflict histories.

This procedure requires at most two low-level searches per conflict before deciding whether to bypass, prune, merge, or split. In the implementation, the results of the trial replans are stored in the low-level result cache, allowing the ordinary split to construct its children without repeating the searches.
Furthermore, conflict counting for a candidate node can terminate as soon as the count reaches $b$, since the candidate can no longer provide a helpful bypass.

\subsection{Merge-and-Restart}
Let $\mathcal{S}=\{m_i,m_j\}$ be the two meta-agents selected for merging, and let $m=m_i\cup m_j$. The updated partition is
\[
    \mathcal{M}' = (\mathcal{M}\setminus\mathcal{S})\cup\{m\}.
\]
CBS* discards OPEN and calls $\mathrm{LowLevelSearch}(m,\emptyset)$ from the original start configuration. A failure in this unconstrained search certifies global infeasibility. On success, the new root uses $\mathcal{M}'$, empty constraints, an empty history, and optimal unconstrained paths for every meta-agent. Paths for unaffected meta-agents can be retained from the previous root; in the implementation, they are retrieved from the exact low-level result cache with an empty constraint set. In particular, their constrained paths from the expanded node are \emph{not} retained. The new root cost is recomputed under the chosen objective.

A restart permanently coarsens the global partition, so the same merge cannot be committed independently in sibling branches. Both the low-level result cache and the timeless suffix cache remain valid across restarts. Feasibility of an intermediate merged group does not prevent it from participating in a later merge.

\section{Detailed Low-Level Search Procedure}\label{app:low-level-search}
Algorithm~\ref{alg:cbs-star-low-level} computes an optimal joint path for meta-agent $m$ under a finite set of CBS constraints $\mathcal{C}$. We first describe the search for SOL; the adaptations to makespan and standard SOC are given in Section~\ref{sec:objective-specific-search}. All agents have distinct starts and distinct goals, and all edges and wait actions have unit duration. Edge constraints generated by CBS forbid non-wait traversals; this assumption is used in the terminal test below.

\subsection{State Representation and Constraint Horizon}
Let $r = |m|$, let $q = (v_i)_{a_i \in m}$ be a collision-free joint configuration, and let $q_{\mathrm{goal}} = (g_i)_{a_i \in m}$. Only constraints on agents in $m$ are relevant:
\[
  \mathcal{C}_m = \{c\in\mathcal{C}:\mathrm{agent}(c) \in m\}.
\]
Let $H_m$ be the maximum time index of a constraint in $\mathcal{C}_m$, with $H_m = -1$ if $\mathcal{C}_m = \emptyset$. A vertex constraint at time $\tau$ forbids occupancy at that time; an edge constraint at time $\tau$ forbids a transition starting at that time. The implementation uses the conservative predicate
\[
    \mathrm{HasFutureConstraint}(m,t,\mathcal{C}) \equiv t \leq H_m.
\]
In particular, a vertex constraint at the current time may already have been checked, but retaining the time coordinate for one additional step is harmless. At the boundary time $t=H_m+1$, every constraint has expired. With empty constraints, the search can enter the timeless phase immediately at time zero.

The time-expanded search uses states $(q,t)$. It rejects the initial configuration if it violates any applicable vertex constraint at time zero. The implementation compiles $\mathcal{C}_m$ into hash tables indexed by local agent index and time, with sets of forbidden vertices and directed edges at each index.

\subsection{Valid Joint Successors}
For $q=(v_i)_{a_i \in m}$ and $q'=(v_i')_{a_i \in m}$, the procedure $\mathrm{ValidSuccessors}(q,t,m,\mathcal{C})$ returns exactly the configurations satisfying the following conditions:
\begin{enumerate}
\item For every $a_i \in m$, $v_i' = v_i$ or $(v_i,v_i') \in E$.
\item For every distinct pair $a_i,a_j \in m$, $v_i' \neq v_j'$ and $\neg(v_i = v_j' \land v_j = v_i')$.
\item For every $a_i \in m$, neither $\langle a_i,v_i',t+1\rangle$ nor $\langle a_i,v_i,v_i',t\rangle$ belongs to $\mathcal{C}_m$.
\end{enumerate}
The current configuration must also satisfy its vertex constraints, an invariant ensured by initialization and successor generation. The SOL transition cost is
\[
  \Delta_m(q,q') = \sum_{a_i \in m} \mathbf{1}[(v_i,v_i')\neq(g_i,g_i)].
\]
The implementation constructs a joint move incrementally, assigning one agent at a time. A hash set of assigned destination vertices detects vertex conflicts. Opposing traversals are checked against previously assigned moves. The indexed constraints are checked for each assigned move, and invalid partial assignments are pruned immediately. Every valid complete joint move remains reachable by this enumeration.

\subsection{A* Bookkeeping and Terminal Test}
For each generated state, the solver records its smallest known $g$-value and its parent. A successor $(q',t+1)$ has candidate cost $g(n) + \Delta_m(q,q')$. It is inserted only if the candidate improves the stored cost or the state has not been encountered previously. A better route can reopen a state; outdated heap entries are skipped when popped. Nodes are ordered by $f=g+h$, breaking low-level ties by smaller $h$ and then a deterministic insertion counter.

At a joint goal state, $\mathrm{SafeTerminal}(m,t,\mathcal{C})$ tests whether the agents can remain at their respective goals indefinitely. Since ordinary CBS edge constraints prohibit only non-wait traversals, this is equivalent to checking that there is no constraint $\langle a_i,g_i,\tau\rangle\in\mathcal{C}_m$ with $\tau\geq t$. If such a constraint exists, reaching the joint goal configuration is not sufficient: the meta-agent must find a continuation satisfying that constraint. For a generalized solver admitting explicit wait-edge constraints, the terminal test would also have to check future forbidden goal-to-goal transitions.

\subsection{Timeless Search and Incumbent Management}
At a node $n$ whose state is $(q,t)$ and for which $t>H_m$, the remaining problem depends only on $q$. The procedure $\mathrm{ShortestPathNoTime}(q,q_{\mathrm{goal}},m)$ performs A* on the finite graph of joint configurations, using the movement and internal-conflict conditions above, but no temporal constraints. If successful, it returns a minimum-cost suffix $\rho$ beginning at $q$ and ending at $q_{\mathrm{goal}}$. If $q=q_{\mathrm{goal}}$, the suffix consists of the single configuration $q$ and has zero cost. If OPEN is exhausted, the procedure returns \textsc{Fail}.

The complete candidate path is obtained by concatenating the prefix ending at $q$ with the suffix, omitting the duplicate copy of $q$. Its total cost is $g(n)+\mathrm{cost}(\rho)$. The best feasible candidate found so far is stored as an incumbent with cost $c_{\mathrm{best}}$; initially no incumbent exists and $c_{\mathrm{best}}=\infty$. A boundary state does not generate any further time-expanded successors, even if its timeless search fails. The algorithm continues examining the remaining time-expanded frontier, since another prefix may lead to a cheaper feasible completion. It returns the incumbent when its cost is at most the smallest valid $f$-value remaining in OPEN, or when OPEN is exhausted. If no incumbent or safe terminal state is found, exhaustion establishes infeasibility.

The admissible heuristic used by both phases is described in Section~\ref{sec:objective-specific-search}. Low-level searches may be interrupted by an experimental deadline; this produces a separate timeout status, never \textsc{Fail} or an optimality certificate.

\section{Supported Objective Functions}\label{sec:objective-specific-search}
Let $T_i$ be the permanent goal-arrival time of agent $a_i$. The standard SOC objective is $\sum_iT_i$, and makespan is $\max_iT_i$. SOL instead counts one unit per movement or waiting transition except for a goal-to-goal wait, even if the agent later leaves its goal. For example, if an agent at its goal waits for three time steps and then leaves and returns, these three waits contribute zero to SOL but contribute three to SOC. The distinction matters for state representation and the choice of objective-specific cost functions.

\subsection{Sum of Loss and Makespan}
SOL is additive over consecutive joint configurations. Under makespan, each joint transition instead incurs unit cost, independently of the number of agents that move or wait. Thus, the two-phase search in Algorithm~\ref{alg:cbs-star-low-level} also applies to makespan, with $g(n)=t$ in the time-expanded phase and unit-cost transitions in the timeless phase. Under both objectives, a safe joint goal state can be accepted as terminal immediately.

The high-level node cost aggregates the optimal constrained costs of its meta-agents. For SOL (and SOC), this is their sum; for makespan, it is their maximum. Under makespan, the bypass criterion still requires preservation of the \emph{individual meta-agent's} optimal cost, not merely the maximum over the entire node. This maintains the invariant that every group path is individually optimal for its constraint set.

\subsection{Standard Sum of Costs}
Unlike SOL, SOC is not generally additive over consecutive configurations alone. To represent it exactly, the implementation augments the joint configuration with a finite \emph{settled mask} $\sigma\in\{0,1\}^{r}$. A bit equal to one indicates that the corresponding agent has committed to remaining at its goal indefinitely. All agents are initially unsettled, including agents that start at their goals. The time-expanded state is $(q,t,\sigma)$ and the timeless state is $(q,\sigma)$. The mask is retained across the phase boundary.

Two types of transitions are allowed:
\begin{itemize}
\item \textbf{Settlement.} Any nonempty subset of unsettled agents currently at their goals may be marked as settled without changing $q$ or $t$ and at zero cost. Once settled, an agent must wait at its goal in all future time-advancing transitions. The implementation enumerates the nonempty subsets of eligible agents.
\item \textbf{Movement.} Generate a valid joint move $q\to q'$ in which every settled agent waits. The mask is unchanged, time advances by one step, and the transition incurs cost $r-\|\sigma\|_1$, where $\|\sigma\|_1$ is the number of settled agents.
\end{itemize}
Only a state in which every agent is settled can terminate; during the time-expanded phase it must additionally pass the safe terminal test. Settling an agent too early cannot yield a feasible path if a later vertex constraint forbids its goal occupancy. Such commitments may be explored, but the corresponding states will not produce a valid completion. The low-level search retains alternatives in which the agent is not yet settled.

For any feasible MAPF path, settling each agent exactly at its permanent arrival yields an augmented path whose accumulated cost equals its SOC. Conversely, the projected movement path of any feasible augmented path has permanent arrival times no later than the corresponding settlement times, and therefore its SOC is no larger than the augmented cost. It follows that the minimum augmented cost equals the minimum SOC over feasible movement paths. In an optimal augmented path, settlement can be chosen at permanent arrival, so the returned movement path is SOC-optimal. Zero-time settlement transitions are omitted when reconstructing the returned sequence of configurations.

Duplicate detection, parent pointers, and best-cost records use the full augmented state. The cost of a timeless SOC suffix is the additional cost computed by the suffix search with the inherited mask; it is not obtained by treating that suffix as an independent instance with all agents initially unsettled. This preserves the cost accounting across the phase boundary.

\subsection{Heuristic Functions}
Let $d(v,g_i)$ denote the shortest-path distance from $v$ to $g_i$ in the underlying graph, ignoring other agents and CBS constraints. For SOL, we use the sum-of-individual-costs (SIC) heuristic~\cite{standley2010finding,sharon2012conflict}:
\[
  h(q)=\sum_{a_i\in m}d(v_i,g_i).
\]
For SOC, the heuristic sums these distances over unsettled agents only:
\[
    h(q,\sigma) = \sum_{i \colon \sigma_i = 0}d(v_i,g_i).
\]
For makespan, we instead use
\[
    h(q) = \max_{a_i\in m} d(v_i,g_i).
\]
All three heuristics are admissible and consistent. Each unsettled agent needs at least its independent shortest-path distance in future movement steps. A movement transition decreases the distance of any one agent by at most one; under SOL a free goal-to-goal wait leaves the distance unchanged. Under SOC, settling an agent at its goal removes a zero term. Under makespan, the maximum individual distance decreases by at most one in any joint step. Consequently, none of the heuristic values can decrease by more than the corresponding transition cost.

We precompute each agent's distance table by running BFS backward from its goal (on the reverse graph if edges are directed). This takes $\mathcal{O}(|V|+|E|)$ time per agent. With expected constant-time hash-table access, each meta-agent heuristic evaluation requires $\mathcal{O}(r)$ time. An agent with no individual path from its start to its goal can be rejected before search. The implementation supports all three objectives for CBS*; the evaluated CBS baseline supports SOL and makespan. All reported comparisons use SOL.

\section{Proofs of the Theoretical Results}\label{app:proofs}
We consider the discrete-time MAPF formulation in Section~\ref{sec:problem-formulation} on a finite graph with distinct start and goal vertices. Throughout the proofs, low-level searches run without an externally imposed time limit. A timeout in the experimental implementation is an interruption of the algorithm, not a proof of infeasibility. We first establish the low-level guarantees required by the high-level proofs. The auxiliary result below is not separately numbered. The subsequent lemma and theorems are restated using their original numbering.

\paragraph{Correctness of the low-level search.}
For any meta-agent $m$ and finite set of ordinary CBS constraints $\mathcal{C}$, Algorithm~\ref{alg:cbs-star-low-level} terminates and either returns a minimum-cost joint path satisfying $\mathcal{C}_m$ or correctly reports \textsc{Fail}.

\begin{proof}
Let $H_m$ be the maximum relevant constraint time, or $-1$ when there are no constraints. In the time-expanded phase, every reachable state has a time coordinate in $\{0,\ldots,H_m+1\}$. A state at time $H_m+1$ does not generate a successor in this phase. Since the joint configuration space is finite, the time-expanded state space is finite. For SOC, the additional mask has at most $2^{|m|}$ values and does not affect finiteness.

The timeless search is also finite: its states are joint configurations (or configurations and settled masks for SOC). Both phases have nonnegative transition costs and retain a newly generated state only when its accumulated cost strictly improves the stored value. With the consistent heuristic of Section~\ref{sec:objective-specific-search}, valid A* expansions have final optimal $g$-values for their states; outdated heap entries are discarded. In particular, zero-cost transitions do not generate an infinite sequence of duplicate expansions. Every timeless invocation therefore terminates, and there are finitely many such invocations. Thus the entire low-level search terminates.

For soundness, the initial configuration is checked at time zero, and every time-expanded transition satisfies the movement, internal-conflict, and relevant CBS constraint conditions. Any safe terminal state can be extended by waiting indefinitely without violating constraints. A timeless suffix consists of legal internally collision-free transitions, and since it starts after $H_m$, it cannot violate a temporal constraint. Concatenating it with the prefix therefore yields a feasible path. For SOC, the projected path additionally respects every permanent settlement commitment. Hence every returned path is feasible.

For completeness and optimality, consider any feasible joint path. Either it terminates safely before the boundary, or its prefix reaches a state at time $H_m+1$. In the latter case, the remaining suffix is a feasible continuation in the timeless state space. For SOC, choose the mask transitions at the agents' permanent arrival times so that the augmented path has exactly the original SOC. The state representation retains all information relevant to the remaining feasible continuations and their additional costs. Thus replacing a prefix by a cheaper prefix reaching the same state cannot eliminate a feasible continuation or increase its total cost.

Suppose that a feasible completion of cost $C$ has not yet been found or dominated by an incumbent of cost at most $C$. The standard A* frontier argument implies that a valid OPEN entry lies on a prefix of such a completion (possibly replaced by a cheaper prefix reaching the same state), with $f\leq C$ by admissibility. If that entry is a boundary state, an optimal timeless search either finds a suffix of cost no greater than the corresponding feasible suffix or, if no such continuation exists, correctly eliminates that boundary state. Since the boundary state under consideration has a feasible continuation, the former applies. If the entry is an earlier safe terminal state, its path itself is feasible and its $f$-value equals its cost. Therefore the frontier property is preserved until a completion of cost at most $C$ has been established.

If a safe terminal state is selected for return, its cost equals the minimum valid $f$-value and is strictly smaller than the incumbent cost if an incumbent exists (otherwise the incumbent-return test would have fired first). Hence no cheaper feasible completion remains. Similarly, an incumbent can be returned when $c_{\mathrm{best}}$ is at most the smallest valid $f$-value in OPEN, because no undiscovered feasible completion can be cheaper. If OPEN is exhausted, the frontier property implies that an existing incumbent is optimal or that no feasible completion exists. In the latter case, returning \textsc{Fail} is correct. For SOC, the equivalence between the minimum augmented cost and the minimum original SOC established in Section~\ref{sec:objective-specific-search} completes the argument.
\end{proof}

\noindent\textbf{Lemma~\ref{lem:infinite-branch-loop} (restated).} \emph{CBS* cannot generate an infinite CT branch along which the meta-agent partition remains fixed.}\par
\begin{proof}
Suppose, for contradiction, that there is such an infinite branch. Regard a successful bypass as a unary replacement step in the branch, although in the implementation it replaces the current CT node without adding a constraint. Every bypass strictly decreases the nonnegative integer $F(\Pi)$, the total number of pairwise conflict events. Consequently, an infinite suffix consisting only of bypasses is impossible. A pruned or conflict-free node cannot have a descendant. Because no merge occurs on the assumed branch, it must therefore contain infinitely many ordinary conflict splits.

At each ordinary split, a constraint corresponding to the selected conflict is added to each surviving child. On the branch, that constraint is new: if it had already been present, the paths stored at the parent, which satisfy all applicable constraints, could not exhibit the prohibited occupancy or traversal. Constraints are never removed within the fixed-partition stage. For any finite integer $H$, the number of possible vertex and edge constraints with time indices at most $H$ is finite; it is at most
\[
  k(|V|+|E|)(H+1),
\]
where $E$ here counts directed traversals (or both directions of each undirected edge). It follows that the times of the conflicts selected for ordinary splitting must be unbounded along the branch.

There are only finitely many spatial conflict signatures: they contain a pair of individual agent identities and either a vertex or the respective directed traversals of an edge, without a time coordinate. Consequently, some signature $s$ occurs at unbounded times among the infinitely many ordinary splits on the branch. Let $t_0$ be the time at its first selected split on this branch. At any later split node with signature $s$, the history contains a value $\tau\leq t_0$, since history records the minimum of all previous selected split times. The two meta-agents $m_i,m_j$ involved in $s$ are fixed throughout the branch; let $r=|m_i|+|m_j|$. They are distinct, since paths within a meta-agent are internally collision-free.

For a later node with signature $s$ at time $t>t_0$, Algorithm~\ref{alg:detect-joint-loop} satisfies the recurrence condition and examines the interval $[\tau,t_{\max}]$, where $t_{\max}\geq t-1$. The sequence of combined configurations in this interval has at least $t-t_0$ elements and takes values in a set of size at most $|V|^r$. Choose a later ordinary split with $t-t_0>|V|^r$, which exists by unboundedness. The pigeonhole principle guarantees that two distinct time steps in the interval have the same combined configuration. Algorithm~\ref{alg:detect-joint-loop} therefore returns the two involved meta-agents as merge candidates.

Since the selected node was assumed to perform an ordinary split, no helpful bypass was found and at least one ordinary child is feasible. Under Algorithm~\ref{alg:cbs-star-high-level}, however, these conditions together with a detected joint loop necessarily cause a merge instead of a split. This contradicts both the assumed ordinary split and the fixed partition along the branch. Hence no such infinite branch exists.
\end{proof}

\noindent\textbf{Theorem~\ref{thm:termination-unsolvable} (restated).} \emph{CBS* terminates on every MAPF instance. If no feasible solution exists, it returns \textsc{No-Solution}.}\par
\begin{proof}
Every low-level search terminates by the preceding argument. The high-level operations on each finite set of paths and constraints, including conflict detection, joint-loop detection, bypass testing, and rebuilding a root, also terminate. Thus any nonterminating execution would have to perform infinitely many high-level expansions.

Initially the global partition consists of $k$ singleton meta-agents. Each merge replaces two distinct groups by their union, decreasing the number of groups by one. The partition never becomes finer, and at most $k-1$ merges can occur. If a merge fails in its unconstrained joint search, the algorithm terminates immediately. Otherwise, it creates a new search stage with the updated partition. In a hypothetical nonterminating execution, there is therefore a final stage, with no further merge, during which the partition remains fixed.

The CT of that stage is rooted and finitely branching: each ordinary split generates at most two children, and each helpful bypass can be viewed as a unary replacement step. Infinitely many expansions in that stage would imply infinitely many nodes in this tree. By K\"{o}nig's infinity lemma, the tree must then contain an infinite branch along which the partition remains fixed. This contradicts Lemma~\ref{lem:infinite-branch-loop}. Hence CBS* terminates on every instance.

If the instance is unsolvable, soundness of the paths and the conflict test precludes returning a conflict-free solution. The remaining possible terminating outcomes are failure of an unconstrained root search, failure of a merged group's unconstrained search, or exhaustion of OPEN. Each returns \textsc{No-Solution}. Therefore CBS* returns \textsc{No-Solution} on every unsolvable instance.
\end{proof}

\noindent\textbf{Theorem~\ref{thm:optimality} (restated).} \emph{If a feasible solution exists, CBS* returns an optimal solution.}\par
\begin{proof}
Fix an optimal solution $\Pi^*$ of cost $C^*$. For any CT node $N$, each stored meta-agent path is optimal among internally collision-free paths satisfying the constraints in $N.\mathcal{C}$ that apply to that group. This invariant holds at initialization and is preserved by every replan. A bypass retains the old constraints and uses a path of the same individual group cost, so it also preserves this invariant. In a new root following a merge, every meta-agent has an optimal unconstrained path.

For SOL and SOC, $N.\mathrm{cost}$ is the sum of the optimal constrained group costs. For makespan, it is the maximum of these costs. Let $\Pi$ be any globally feasible solution satisfying $N.\mathcal{C}$. Restricting $\Pi$ to a group gives an internally collision-free path satisfying the group's constraints, so its cost is at least that group's optimum. Summing or taking the maximum, as appropriate, gives
\[
 N.\mathrm{cost}\leq \mathrm{cost}(\Pi).
\]
Thus every node cost is a lower bound for the feasible solutions in its constraint region.

We maintain the invariant that, before an optimal solution is returned, OPEN contains a node $N^*$ whose constraints are satisfied by $\Pi^*$ and whose cost is at most $C^*$. At the initial root this is immediate, since every group can follow its projection of $\Pi^*$ and the constraint set is empty. If an expanded node does not cover $\Pi^*$, a bypass, split, or branch pruning at that node leaves the invariant unchanged. If it does cover $\Pi^*$, consider the following cases.
\begin{itemize}
\item \textbf{Bypass.} The replacement retains the same constraint set and the same group cost; it therefore still covers $\Pi^*$ with a lower-bound cost at most $C^*$.
\item \textbf{Ordinary split.} Since $\Pi^*$ has no vertex or edge-swap conflicts, it must satisfy at least one of the two constraints introduced to resolve the selected conflict. The low-level search for that child cannot fail: the projection of $\Pi^*$ to the replanned group is a feasible witness. Its new cost is still a lower bound on $C^*$.
\item \textbf{Pruning.} If both ordinary children are infeasible, neither can cover $\Pi^*$; by the coverage property of splitting, their parent cannot cover it either. Hence pruning cannot remove the last node covering $\Pi^*$.
\end{itemize}
A merge-and-restart operation may discard nodes covering $\Pi^*$ regardless of which node is expanded, so it must be considered separately. The unconstrained merged group can always follow the projection of $\Pi^*$; therefore its joint search cannot fail. The unaffected groups likewise admit their unconstrained projections. CBS* replaces OPEN by a new root with the coarser partition and empty constraints. The same solution $\Pi^*$ satisfies those constraints, and the lower-bound argument gives the new root a cost at most $C^*$. Hence restarting restores the invariant even though the old tree is discarded.

It follows that a feasible instance cannot terminate through an unconstrained low-level failure or an empty OPEN list. By Theorem~\ref{thm:termination-unsolvable}, CBS* must eventually return a conflict-free node $N$. At the time it is selected, the OPEN invariant and minimum-cost selection imply
\[
 N.\mathrm{cost}\leq N^*.\mathrm{cost}\leq C^*.
\]
Since the paths of $N$ form a feasible solution, their cost is also at least $C^*$. Thus $N.\mathrm{cost}=C^*$, and the returned solution is optimal. The proof uses best-first selection within each search stage and does not require that selected CT costs be nondecreasing across restarts.
\end{proof}

Together, these results establish completeness and optimality of CBS* under the discrete MAPF model, for SOL and the objective-specific adaptations described above.

\section{Runtime Analysis}\label{app:runtime}
We analyze the global merge-and-restart variant, first for SOL (the experimental objective). We distinguish the search work of an uncached low-level query from cache lookups, path copying, and other bookkeeping. Bounds below assume unit-cost access to individual vertices, expected constant-time hash-table operations on fixed-size keys, a binary heap for OPEN, and search without verbose diagnostic logging.

\subsection{Conflict and Joint-Loop Detection}
Let $T$ be the latest explicit time step of any path in the current CT node. Given direct access to the individual agent locations, a time-indexed scan of vertex occupancies and directed traversals requires expected $\mathcal{O}(k(T+1))$ time. The same bound applies to the pairwise conflict count used for bypassing: when another agent occupies a previously occupied vertex, it adds the number of earlier occupants; when an agent traverses an edge, it adds the number of earlier reverse traversals. This counts pairwise events without materializing all pairs. At most one parent count and two candidate counts are needed per conflicting expansion.

The selected spatial signature is a fixed-size key, and its history lookup requires expected constant time. When recurrence is established, let $r_{ij}=|m_i|+|m_j|$ and let $D=\max(0,t_{\max}-\tau+1)$ be the number of time steps in the detection interval. Each pair-configuration comparison and hash computation takes $\mathcal{O}(r_{ij})$ time. Thus, including the scan to identify the candidate groups, Algorithm~\ref{alg:detect-joint-loop} requires expected
\[
 \mathcal{O}(k+D r_{ij})
\]
time and $\mathcal{O}(D r_{ij})$ auxiliary space as a conservative bound on the stored configurations and their keys. The implementation stores references to immutable path configurations rather than copying every tuple. Since $D\leq T+1$ and $r_{ij}\leq k$, loop detection has at most linear dependence on the horizon, $\mathcal{O}(k(T+1))$, rather than the quadratic cost of enumerating all pairs of time steps. The space and copying costs of histories themselves are considered below.

\subsection{Low-Level Search}
For a meta-agent $m$ of size $r$, let $Q_r$ be the number of internally collision-free joint configurations. We have
\[
 Q_r\leq |V|(|V|-1)\cdots(|V|-r+1)\leq |V|^r.
\]
Let $\Delta$ denote the maximum number of actions available to a single agent, including waiting. The maximum number of complete candidate joint moves at a configuration is $\Delta^r$. The incremental joint-successor generator may additionally examine partial assignments. There are at most $\sum_{j=0}^{r}\Delta^j$ such assignments, and a newly assigned move may be compared with up to $r-1$ previously assigned moves. In particular, a conservative bound on work per expansion, including the heuristic and successor-key computations, is $\mathcal{O}(r^2\Delta^r)$ before priority-queue operations.

Let $H_m$ be the maximum applicable constraint time and set $b=H_m+1$ ($b=0$ in the unconstrained case). There are at most $(b+1)Q_r$ time-expanded states. At the boundary $t=b$, a distinct configuration can trigger one timeless query. Let $B$ denote the number of such queried configurations, so $B\leq Q_r$. Each uncached timeless search visits at most $Q_r$ states. With the consistent heuristics, stale heap entries do not cause an additional expansion of an already optimally expanded state. Hence the number of valid expansions is bounded by
\[
   (b+1)Q_r+BQ_r.
\]
This is an upper bound without taking advantage of cached suffixes or early terminal returns. The resulting expansion and successor-generation work is bounded by
\begin{equation}
\label{eq:ll-work}
 W(r,b)=\mathcal{O}\bigl(((b+1)Q_r+BQ_r)r^2\Delta^r\bigr).
\end{equation}
A worst-case bound follows by substituting $B\leq Q_r\leq |V|^r$:
\[
 W(r,b)=\mathcal{O}\bigl(((b+1)|V|^r+|V|^{2r})
 r^2\Delta^r\bigr).
\]
For a binary heap with lazy deletion, the number of generated heap entries in any one search is bounded by its number of examined transitions plus its initial state. Heap operations introduce an additional logarithmic factor, bounded by $\mathcal{O}(\log(2+(b+1)Q_r\Delta^r))$ per insertion or pop. This factor is included when estimating actual priority-queue work.

The remaining low-level bookkeeping includes indexing the relevant constraints, checking safe termination, reconstructing paths, and evaluating their costs. If $c_m=|\mathcal{C}_m|$, indexing takes expected $\mathcal{O}(c_m+r)$ time, and a safe-terminal check may scan $\mathcal{O}(c_m)$ entries. There can be at most $b+1$ joint-goal states in the timed phase for SOL and makespan. Each boundary candidate has a prefix of length $b$ and a simple timeless suffix with at most $Q_r$ configurations. Thus reconstruction, concatenation, and cost computation across boundary candidates require at most $\mathcal{O}(Br(b + Q_r + 1))$ work. These terms, plus the heap cost of Equation~\ref{eq:ll-work}, give a conservative per-query bound $L(r,b,c_m)$:
\begin{align*}
    L(r,b,c_m) = \mathcal{O}\bigl(&W_0\log(2 + (b+1)Q_r\Delta^r)\\
    &+(b+1)(c_m+r)\\
    &+(B+1)r(b+Q_r+1)\bigr),
\end{align*}
where $W_0 = ((b+1)Q_r + BQ_r)r^2\Delta^r$. This bound assumes constraints relevant to $m$ have already been identified; extracting them from the full node constraint set is accounted for at the high level. For an unconstrained query, only the initial boundary configuration can be passed to the timeless phase, so $b=0$ and $B \leq 1$. In particular, an unconstrained singleton query has at most $|V|$ states and $\Delta$ successors per state, yielding $\mathcal{O}(|V| \Delta \log(2 + |V|\Delta))$ time including heap operations.

For SOC, the mask augments the joint configuration space to at most $\widehat Q_r = 2^rQ_r$ states per time layer. There are at most $\Delta^r$ movement choices and at most $2^r-1$ nonempty settlement subsets. The same finite-state analysis applies with $Q_r$ replaced by $\widehat Q_r$, $B\leq\widehat Q_r$, and an upper bound of $\mathcal{O}(r^2\Delta^r + r2^r)$ successor-generation work per expansion. The heap-operation bound replaces $\Delta^r$ with $\Delta^r + 2^r-1$ to account for settlement transitions. The safe-terminal check occurs only for all-settled goal states. Makespan uses the same state counts as SOL.

\subsection{High-Level Search and Restarts}
Let $X$ be the total number of high-level expansions over all search stages, $J$ the number of merge attempts in restart mode, and $r_{\max}$ the largest meta-agent size encountered. Each conflicting expansion can perform at most two trial low-level searches for bypassing. If neither trial is helpful and the node is split, the trial results suffice to construct its children. In the actual implementation the split makes up to two additional cache queries, but these cannot initiate new searches because the trial queries have identical keys. A merge triggers one additional unconstrained joint search. Each unchanged group is retrieved through a cache query at the new root, not replanned from scratch.

Thus there are at most $k+2X+J\leq k+2X+k-1$ uncached low-level search invocations. The bound includes the initial $k$ singleton queries and counts the merged group's query even if it happens to hit the cache. The number of low-level API calls, including cache hits, is larger: a conservative upper bound is $k+4X+kJ$. The cost of those extra calls includes constraint-key construction and copying a cached path; cache hits are not assumed to take constant time in total. This distinction matters when interpreting the low-level call counters recorded by the implementation.

Each fixed-partition stage has branching factor at most two when bypass replacements are represented as unary steps. A global merge discards the current frontier rather than adding a merge child to it. There are at most $k-1$ such partition coarsenings across the entire execution, including a merge whose joint search fails. The number of successfully constructed replacement roots is no larger than the number of merge attempts.

\subsection{Overall Running Time}
Let $T$ bound the maximum path horizon among all CT path sets processed during the run, including trial paths, and let $C_{\max}$ and $P_{\max}$ bound the numbers of constraints and history entries in any processed node. Let $b_{\max}$ bound the constraint boundary in any query. For a fixed set of groups, storing individual path views, scanning conflict events, and recomputing group or node costs require at most $\mathcal{O}(k(T+1))$ work per candidate. Forming new constraint sets, extracting relevant subsets, hashing their keys, and copying a changed history can require $\mathcal{O}(C_{\max}+P_{\max}+k)$ work per ordinary expansion. A restart additionally retrieves the cached paths of unaffected groups; their total size is bounded by $\mathcal{O}(k(T+1))$. The total work of discarding old frontier entries is bounded by the total number of generated entries, and the high-level heap operations contribute $\mathcal{O}(X\log(2+X))$ for a completed search.

Combining these bounds with the preprocessing of reverse distance tables, the running time for SOL can be expressed as
\begin{align*}
 \mathcal{O}\bigl(&k(|V|+|E|)+kL(1,0,0)\\
 &+(2X+J)L(r_{\max},b_{\max},C_{\max})\\
 &+(X+J)(k(T+1)+C_{\max}+P_{\max})\\
 &+X\log(2+X)\bigr),
\end{align*}
where $L$ is the conservative per-query bound above, interpreted using worst-case $Q_r$ and $B$. This expression suppresses constant factors from repeated cached trial queries; for a restart the $\mathcal{O}(k)$ unaffected queries have empty constraints, and their total path-copying cost is covered by the $k(T+1)$ term. The same decomposition applies to SOC with the augmented low-level bound, and to makespan with the original state counts.

The bound is output-sensitive in the high-level expansions and the horizons reached during search; it is not a tight closed-form bound solely in the input size. CBS* retains exponential worst-case dependence on the number of jointly planned agents, and the CT may be very large even within a single stage. The benefit of the structural merge test is that its work is linear in the scanned horizon and its eventual activation prevents infinite fixed-partition search. Caching and pruning invalid partial moves can substantially reduce repeated work in practice without weakening the guarantees.

\section{Counterexample to Temporally-Relative Duplicate Pruning}\label{app:trdp}
Temporally-relative duplicate pruning (TRDP)~\cite{walker2024completeness} augments CBS with constraints intended to eliminate repeated joint configurations. We show that, even in classical discrete-time MAPF, these constraints do not guarantee termination: there exists an unsolvable instance for which CBS+TRDP, with admissible conflict selection and shortest-path tie-breaking, generates an infinite CT branch.

\subsection{TRD Constraints in Discrete Time}
Let $Q(t)=(\pi_1(t),\ldots,\pi_k(t))$ denote the joint configuration represented by the individual paths at time $t$. In synchronous MAPF, a temporally-relative duplicate (TRD) occurs when $Q(s)=Q(s+d)$ for some $d>0$. As in Algorithm~1 of \citet{walker2024completeness}, TRD detection precedes ordinary motion-conflict detection. For a selected repetition, the algorithm generates one child per agent, imposing a constraint that breaks that agent's repetition at the specified offset. In the synchronous setting, we denote this constraint by $D_i(s,d)$, requiring
\begin{equation}
    \pi_i(s)\neq\pi_i(s+d).
    \label{eq:trdp-discrete-constraint}
\end{equation}
This is the singleton loop-start case of the TRD constraints in Section~6.2 of \citet{walker2024completeness}.\footnote{The interval in their Algorithm~2 is written as half-open, whereas the membership test in Algorithm~3 includes both endpoints. We use the intended discrete-time interpretation in which a synchronous loop-start time $s$ is included (including the initial state when $s=0$). Thus the example gives the pruning rule its intended effect rather than exploiting an empty interval.} Importantly, $D_i(s,d)$ does not forbid the agent from revisiting the same vertex at other offsets.

We analyze the basic CBS+TRDP algorithm under the standard SOC objective, without the optional bypass procedure. When multiple nonterminal joint repetitions exist, select the one with the latest ending time, breaking any remaining ties by earliest starting time. Algorithm~2 of \citet{walker2024completeness} does not prescribe a selection order. Among minimum-cost individual paths satisfying all applicable constraints, prefer those with the fewest non-wait moves, and then choose lexicographically with respect to the vertex order $R \prec u \prec L \prec v$. These fixed choices are sufficient for the counterexample; no claim about every possible selection or tie-breaking rule is needed to refute an unconditional termination guarantee.

\subsection{An Unsolvable Four-Vertex Instance}
Consider the path graph $L$--$u$--$v$--$R$. Agent $a_1$ starts at $u$ and has goal $v$, while $a_2$ starts at $v$ and has goal $u$. The instance is unsolvable because the relative order of the agents on a path cannot be reversed without a vertex or edge-swap conflict. However, the two additional vertices allow the individual agents to break particular TRDs by moving away from their goals.

Table~\ref{tab:trdp-trace} gives an initial branch under the above rules. Each row adds one constraint to those inherited from its parent and replans only the constrained agent. All paths are shortest paths satisfying the corresponding accumulated constraints. At $N_2$, both agents wait for one time step before attempting the swap, producing a TRD of $(u,v)$ at times $0$ and $1$. The subsequent TRD and ordinary conflict splits introduce detours through $L$ and $R$. At $N_9$, the original configuration $(u,v)$ recurs at times $0$ and $4$, despite the accumulated constraints. The following construction shows that such recurrences can continue indefinitely.

\begin{table*}[!ht]
\centering
\caption{Initial CT branch of CBS+TRDP on the unsolvable four-vertex path. Constraints are cumulative, and $D_i(s,d)$ denotes the prohibition in Eq.~\eqref{eq:trdp-discrete-constraint}. The last column shows the conflict or TRD selected at each node. For each TRD, the repeated joint configuration, occurrence times, and offset are given.}
\label{tab:trdp-trace}
\small
\begin{tabular}{cllll}
\toprule
Node & Added constraint & $\pi_1$ & $\pi_2$ & Selected conflict or TRD \\
\midrule
$N_0$ & --- & $\langle u,v\rangle$ & $\langle v,u\rangle$ & Edge swap, $t=0$ \\
$N_1$ & $\langle a_1,u,v,0\rangle$ & $\langle u,u,v\rangle$ & $\langle v,u\rangle$ & Vertex $u$, $t=1$ \\
$N_2$ & $\langle a_2,u,1\rangle$ & $\langle u,u,v\rangle$ & $\langle v,v,u\rangle$ & $(u,v)$ at $0,1$ ($d=1$) \\
$N_3$ & $D_1(0,1)$ & $\langle u,L,u,v\rangle$ & $\langle v,v,u\rangle$ & Vertex $u$, $t=2$ \\
$N_4$ & $\langle a_2,u,2\rangle$ & $\langle u,L,u,v\rangle$ & $\langle v,v,v,u\rangle$ & $(u,v)$ at $0,2$ ($d=2$) \\
$N_5$ & $D_2(0,2)$ & $\langle u,L,u,v\rangle$ & $\langle v,R,R,v,u\rangle$ & Vertex $v$, $t=3$ \\
$N_6$ & $\langle a_1,v,3\rangle$ & $\langle u,L,u,u,v\rangle$ & $\langle v,R,R,v,u\rangle$ & $(u,v)$ at $0,3$ ($d=3$) \\
$N_7$ & $D_2(0,3)$ & $\langle u,L,u,u,v\rangle$ & $\langle v,R,R,R,v,u\rangle$ & $(u,R)$ at $2,3$ ($d=1$) \\
$N_8$ & $D_1(2,1)$ & $\langle u,L,L,u,v\rangle$ & $\langle v,R,R,R,v,u\rangle$ & $(L,R)$ at $1,2$ ($d=1$) \\
$N_9$ & $D_1(1,1)$ & $\langle u,L,u,L,u,v\rangle$ & $\langle v,R,R,R,v,u\rangle$ & $(u,v)$ at $0,4$ ($d=4$) \\
\bottomrule
\end{tabular}
\end{table*}

\subsection{An Infinite CT Branch}
We now establish an inductive invariant that accounts for all inherited constraints and guarantees that neither of the two replans used in the construction is pruned.

\begin{lemma}\label{lem:trdp-infinite-branch}
For every integer $d\geq4$, the CT contains a node $B_d$ on the same branch whose paths are
\begin{align}
    \pi_1 &= \langle u,L,u,L^{d-3},u,v\rangle,\label{eq:trdp-p1}\\
    \pi_2 &= \langle v,R^{d-1},v,u\rangle,\label{eq:trdp-p2}
\end{align}
where $x^j$ denotes $j$ consecutive occurrences of vertex $x$. Both paths satisfy all inherited constraints and are optimal individual paths. The selected TRD is the recurrence of $(u,v)$ at times $0$ and $d$.
\end{lemma}

\begin{proof}
In addition to the path forms in Eqs.~\eqref{eq:trdp-p1}--\eqref{eq:trdp-p2}, we maintain the following invariant on the complete set of inherited constraints at $B_d$:
\begin{align*}
\mathcal C_1(d)={}&\{\langle a_1,u,v,0\rangle,\langle a_1,v,3\rangle,\\
 &\quad D_1(0,1),D_1(1,1)\}\\
 &\cup\{D_1(2,j-2)\mid 3\leq j<d\},\\
\mathcal C_2(d)={}&\{\langle a_2,u,1\rangle,\langle a_2,u,2\rangle\}\\
 &\cup\{D_2(0,j)\mid 2\leq j<d\}.
\end{align*}
These constraints are the only constraints imposed on the respective agents along this branch.

\paragraph{Base case.}
Node $N_9$ in Table~\ref{tab:trdp-trace} is $B_4$. Its accumulated constraints are exactly $\mathcal C_1(4)$ and $\mathcal C_2(4)$, and its paths have the required form. To verify the initial trace, each row can be checked directly by applying the added constraint to the replanned agent and minimizing its arrival time (with the stated tie-breaking). In particular, at $N_9$, the initial edge constraint and $D_1(0,1)$ force $a_1$ to be at $L$ at time $1$. Constraint $D_1(1,1)$ forces it back to $u$ at time $2$, and $D_1(2,1)$ together with the vertex constraint at $t=3$ forces it to be at $L$ at time $3$. Thus the earliest goal arrival is at time $5$. For $a_2$, the vertex constraints and $D_2(0,2),D_2(0,3)$ force it to be at $R$ at times $2$ and $3$, also giving earliest goal arrival at time $5$. The tie-breaking selects $R$ at time $1$. The configuration $(u,v)$ occurs at times $0$ and $4$; no later-ending nonterminal repetition exists.

\paragraph{Inductive step.}
Assume the invariant holds at $B_d$. The two paths reach their goals at time $d+1$, and their joint configuration is $(u,v)$ at both time $0$ and time $d$. Other repetitions may occur during the intervening waits at $L$ and $R$, but they end earlier. Thus the selection rule chooses the repetition with offset $d$.

First, follow the TRD child that imposes $D_2(0,d)$ on $a_2$. Because $\pi_2(0)=v$, the accumulated TRD constraints now prohibit $v$ at every time $2,\ldots,d$. The inherited vertex constraints prohibit $u$ at times $1$ and $2$, and the path topology prevents the agent from entering $u$ thereafter until it can again pass through $v$. Consequently, it must occupy $R$ at each time $2,\ldots,d$. Its earliest possible arrival at $u$ is at time $d+2$, attained by the path
\begin{equation*}
    \pi'_2=\langle v,R^d,v,u\rangle.
\end{equation*}
This path satisfies all inherited constraints as well as the new TRD constraint; the tie-breaking selects $R$ at time $1$. The path of $a_1$ remains unchanged. In the resulting child, the joint configuration $(u,R)$ occurs at times $2$ and $d$. This is the latest-ending nonterminal repetition: the subsequent configurations are $(v,v)$ and $(v,u)$. TRD detection takes priority over the vertex conflict at time $d+1$.

Next, follow the TRD child that imposes $D_1(2,d-2)$ on $a_1$. The constraints in $\mathcal C_1(d)$ force $a_1$ to occupy $L$ at time $1$ and $u$ at time $2$, as in the base case. The constraints $D_1(2,j-2)$ for $3\leq j\leq d$ now forbid $u$ at each of those times. Since $v$ is forbidden at time $3$, the agent must be at $L$ at time $3$. From $L$, it cannot reach $v$ without passing through $u$, so it must remain at $L$ through time $d$. Hence the earliest possible arrival at its goal $v$ is at time $d+2$, attained by
\begin{equation*}
    \pi'_1=\langle u,L,u,L^{d-2},u,v\rangle.
\end{equation*}
The path satisfies all inherited constraints and the newly added TRD constraint, and is therefore an optimal individual path. The path of $a_2$ remains $\pi'_2$.

The two successive TRD splits have produced a node with exactly the constraints $\mathcal C_1(d+1)$ and $\mathcal C_2(d+1)$ and the path forms in Eqs.~\eqref{eq:trdp-p1}--\eqref{eq:trdp-p2} with $d$ replaced by $d+1$. In particular, the latest-ending nonterminal repetition is again $(u,v)$, now at times $0$ and $d+1$. Thus this node is $B_{d+1}$, completing the induction.
\end{proof}

The lemma yields the infinite branch
\[
    B_4\longrightarrow B_5\longrightarrow B_6\longrightarrow\cdots,
\]
where each arrow represents the two successive TRD splits described above. Every individual replan on this branch succeeds, and no conflict-free joint solution exists. Therefore, the high-level search cannot exhaust its CT in finitely many expansions. If it expands other branches indefinitely instead, it likewise does not terminate. This establishes a counterexample to the unconditional completeness claim for the basic CBS+TRDP algorithm under the synchronous TRD interpretation and selection rules specified above.

\subsection{Implications for the Termination Argument}
Lemma~6 of \citet{walker2024completeness} uses the finite range of the temporally normalized joint-state representation $\Delta_t(S)$ to conclude that the high-level search space is finite. The construction above demonstrates why this conclusion does not hold: the same normalized joint configuration corresponding to $(u,v)$ recurs at distinct CT nodes $B_d$ with unbounded temporal offsets and increasingly many accumulated constraints. Each TRD split removes a particular repetition, but it does not prevent another occurrence of the same normalized configuration at a different offset. Thus, finiteness of the range of $\Delta_t(S)$ does not imply finiteness of the CT. The finite-search-space claim of Lemma~6, and hence the unconditional termination guarantee of Theorem~7, fail for this allowed realization of the basic algorithm.

In contrast, CBS* does not rely on the finite range of a normalized representation to bound the size of the CT directly. Its structural criterion guarantees that an infinite fixed-partition branch would trigger a merge (Lemma~\ref{lem:infinite-branch-loop}). Each merge permanently decreases the number of meta-agents, and the joint low-level search is complete. This gives a well-founded progress argument and rules out nontermination.

The approaches also differ in their handling of localized infeasibility. TRDP detects global repetitions involving all agents and may generate one child per agent. CBS* examines the two meta-agents involved in the selected conflict; ordinary splits produce at most two children, while a merge restarts the search with a coarser partition. CBS* can therefore establish infeasibility within a small subset of interacting agents without requiring the entire joint configuration to repeat.

\section{Implementation Details}\label{app:implementation}
\subsection{Shared CBS and CBS* Optimizations}
The evaluated CBS baseline is CBS with helpful bypassing (CBS+BP); it does not merge agents or use the joint-loop detector. We use the same singleton search strategy and comparable high-level optimizations in both solvers. In particular:
\begin{itemize}
\item \textbf{Linear conflict detection and counting.} Both solvers use hash-based occupancy and directed-traversal scans for conflict detection and bypass evaluation, as described in Section~\ref{app:high-level}.
\item \textbf{Exact independent distances.} Both precompute per-agent reverse BFS distance tables and use them as admissible heuristics.
\item \textbf{Indexed constraints.} Relevant vertex and edge constraints are compiled into time-indexed sets. CBS* additionally indexes constraints by the agent's local index within its meta-agent.
\item \textbf{Direct singleton planning.} For SOL and makespan, singleton paths are represented as sequences of vertices, avoiding singleton joint tuples and the general joint-successor generator. Once temporal constraints expire, a singleton can use a finite shortest-path search over vertices without generating waits.
\item \textbf{Exact low-level result caching.} The solver caches completed low-level results using the replanned agent or meta-agent and its relevant constraint set as the key. The graph, starts, goals, and objective are fixed for a solver instance. An optimal path or a certified failure can therefore be reused whenever this subproblem recurs. A returned cached path is copied so that its stored representation is not modified. Timeout results are never cached.
\item \textbf{Helpful bypassing.} Both solvers try the ordinary split replans before branching, accept the first equal individual group-cost alternative with a strictly lower conflict count, and discard its trial constraint. If no bypass is accepted, feasible trial paths can be reused by the ordinary split through the low-level cache.
\end{itemize}
The solvers use the same wall-clock limit and SOL cost model in the experiments. The finite singleton low-level search does not by itself provide a termination guarantee for the high-level CBS search on interaction-induced unsolvable instances.

\subsection{CBS*-Specific Optimizations}
In addition to the structural merge criterion and global restart strategy, CBS* employs the following optimizations for groups of agents:
\begin{itemize}
\item \textbf{Conflict-specific joint-loop detection.} The algorithm examines only the two meta-agents involved in the selected conflict and scans the interval beginning at the earliest recorded split time for the same spatial signature. Repeated joint configurations are detected using a hash set.
\item \textbf{Deterministic group indexing.} The sorted tuple of constituent agent IDs is cached for each immutable meta-agent. Joint configurations and paths use this fixed ordering, while conflict detection obtains individual agent path views without repeatedly expanding joint paths into separate copies.
\item \textbf{Incremental joint-successor generation.} The recursive generator assigns moves one agent at a time and rejects invalid partial assignments immediately. It checks vertex occupancy with a hash set, opposing traversals against previously assigned agents, and the relevant time-indexed constraints.
\item \textbf{Unconstrained path reuse at restarts.} Unaffected groups retrieve their empty-constraint results from the exact low-level cache. Their paths are not replanned from scratch and are not replaced by constrained paths from the discarded tree.
\item \textbf{Timeless joint suffix caching.} As detailed below, exact unconstrained suffix results are reused even when the preceding temporal constraints differ.
\end{itemize}

\subsection{Timeless Joint Suffix Caching}\label{app:suffix-cache}
A low-level query may reach the same boundary configuration as another query despite having different constraints before the boundary. Once the temporal constraints have expired, the optimal remaining path no longer depends on those constraints or on the absolute time. This permits additional reuse beyond the exact constrained-result cache.

For SOL and makespan, the suffix-cache key contains the objective, the meta-agent $m$, the current joint configuration $q$, and its goal configuration $q_{\mathrm{goal}}$. For standard SOC, it additionally contains the inherited settled mask $\sigma$. Thus, for the current fixed graph, the keys identify the entire remaining planning problem. The cache stores completed optimal suffixes and certified infeasibility results. For SOC it also stores the additional optimal cost associated with the inherited mask. Returned suffix paths are copied before use; interrupted searches are not inserted into the cache.

The cache is shared across low-level calls and search restarts within a solve. Consequently, distinct constrained queries may reuse the same exact timeless result. This optimization preserves completeness and optimality: every cache hit is equivalent to solving the corresponding finite timeless problem again. The dedicated singleton SOL/makespan suffix routine is not memoized by this joint suffix cache; its complete low-level results are still cached as described above. The SOC suffix routine, including when invoked for a singleton, uses the mask-aware cache.

\subsection{Search Deadlines and Statistics}
The experimental solver propagates a single absolute deadline based on \texttt{time.perf\_counter()} through the CT search and nested low-level searches. In particular, a restart does not reset the time budget. Joint-successor generation periodically checks the deadline even within a single expansion. Timeout is distinguished from certified infeasibility, and a timed-out subproblem must never cause branch pruning or a global infeasibility certificate. Deadline enforcement is cooperative rather than an external process kill, so measured wall-clock time can slightly exceed the nominal limit. The benchmark applies its cutoff to the observed runtime.

The implementation records CT expansions, low-level expansions, bypass attempts and successes, merge opportunities, merge attempts, successful restarts, largest group size, time spent in the different search phases, exact low-level cache hits, and timeless suffix cache hits. A merge attempt is counted even if the merged group's search fails or times out; a restart is counted only after a replacement root is constructed. Consequently, the number of attempted merges need not equal the number of successful restarts. The low-level call count includes cache hits, whereas the corresponding search-expansion count does not. We retain these distinctions in the raw data because the cost of one CT expansion, joint expansion, or cache lookup can differ considerably.

\subsection{Baseline Implementations}
The other four evaluated algorithms use Python adaptations of the corresponding public implementations. We use the same adjacency-list graph representation, start--goal pairs, objective, solution-validation procedure, and wall-clock budget. The algorithm-specific adaptations are as follows:
\begin{itemize}
\item \textbf{LaCAM and LaCAM*.} Both use a common adapter of Okumura's PIBT-based Python implementation, available at \url{https://github.com/Kei18/pylacam/tree/pibt}. The adapter generalizes the graph interface, propagates deadlines, and accepts a random seed. LaCAM stops upon finding a feasible solution; LaCAM* continues cost refinement until optimality is established or the cutoff is reached. The native search objective is SOL. The reported solution cost is also SOL; permanent-arrival SOC is retained only as a separate diagnostic. A feasible incumbent returned at the cutoff is not counted as a completed optimal run.
\item \textbf{EPEA*.} We use a Python port of the C\# implementation from \url{https://github.com/ronistern/mapf}. It retains partial expansion and operator selection: individual operator $\Delta f$ values are computed, attainable sums are identified, and only conflict-free joint successors attaining the current target $\Delta f$ are generated. For SOL, states contain the current configuration and the cost of a joint transition is the sum of the agents' SOL contributions. Operator costs and $\Delta f$ values follow this objective rather than a permanent-arrival SOC formulation.
\item \textbf{ODrM*.} We adapt Wagner's Python implementation from \url{https://github.com/gswagner/mstar_public}. The Python~3 adaptation retains operator decomposition and recursive collision-group expansion, replaces grid-specific policies with exact shortest-path policies over adjacency lists, and uses generic vertex- and edge-swap-conflict tests. It preserves the original SOL transition-cost formulation.
\end{itemize}

\section{Additional Experimental Results}\label{app:additional-results}
We provide additional results for the solvable benchmark evaluation in Section~\ref{sec:solvable-benchmarks}. The benchmark comprises 2,000 instances from ten MovingAI maps~\cite{stern2019multi}, using all 25 random scenarios per map and agent counts $k = 5, 10, \ldots, 40$. All algorithms are evaluated using the sum-of-loss objective under a 30-second wall-clock time limit.

The wall-clock time limit includes solver initialization and search but excludes external solution validation. Returned solutions are independently validated for legal movements, goal attainment, absence of conflicts, and SOL cost. For LaCAM*, a run is considered complete only if optimality is established within the time limit. The benchmark records deterministic instance seeds to support reproducibility.

\subsection{Detailed Runtime Results}
\begin{figure*}[!ht]
\centering
\includegraphics[width=\textwidth]{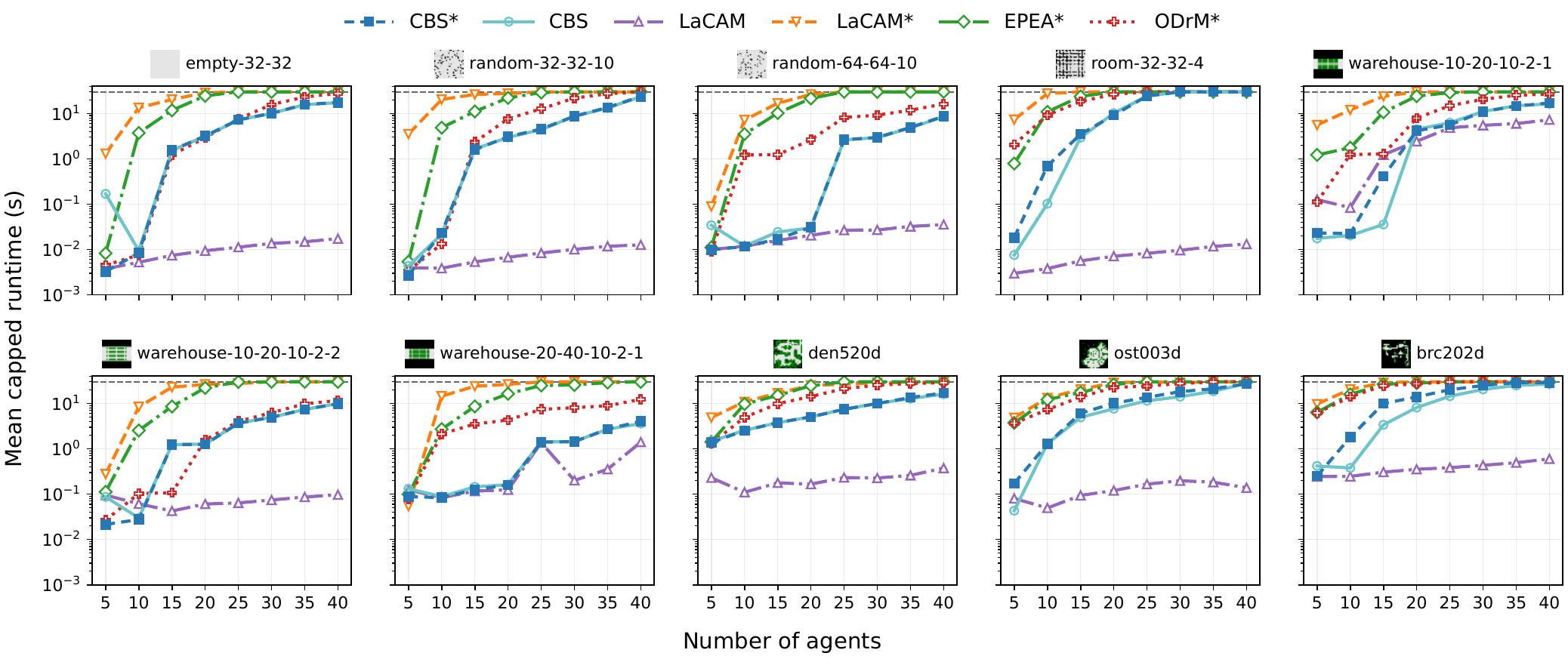}
\caption{Mean capped runtime for each algorithm, map, and number of agents, averaged over 25 instances per configuration. Incomplete runs are assigned the 30-second cutoff. The runtime axis is logarithmic.}
\label{fig:movingai_mean_runtime}
\end{figure*}

Figure~\ref{fig:movingai_mean_runtime} shows the mean capped runtime of each algorithm across the evaluated maps and agent counts, complementing the completion-rate results in Figure~\ref{fig:movingai_completed_runs}.

CBS* achieved the highest completion rate and lowest mean capped runtime among the complete and optimal algorithms on all ten maps. Overall, CBS* completed 75.5\% of the instances with a mean capped runtime of 7.95 seconds, compared with 57.1\% and 13.37 seconds for ODrM*, its closest competitor. The performance advantage was particularly pronounced on irregular game maps and at larger agent counts.

Compared with standard CBS, CBS* achieved nearly identical performance on most maps. The largest differences in mean capped runtime appeared on \texttt{brc202d} (16.08 vs.\ 12.36 seconds) and \texttt{ost003d} (12.21 vs.\ 10.71 seconds), where joint replanning introduced additional computational overhead. Conversely, CBS* achieved slightly lower mean capped runtimes than CBS on \texttt{warehouse-10-20-10-2-1} and \texttt{warehouse-10-20-10-2-2}.

\subsection{Effect of Merging}
CBS* triggered merging on 379 of the 2,000 instances (19\%), performing a total of 985 merge attempts and 984 successful restarts. Despite repeated merging on some instances, the meta-agents remained small: the maximum attempted meta-agent size was two on 294 instances, three on 74 instances, and four on only 11 instances.

Table~\ref{tab:merge_analysis} compares the performance of CBS, CBS*, and ODrM* on instances with and without merge attempts in CBS*.

\begin{table}[!ht]
\centering
\begin{tabular}{lrrr}
\toprule
Metric & CBS & CBS* & ODrM* \\
\midrule
\multicolumn{4}{l}{\textit{Without merging (1,621 instances)}} \\
Completion (\%) & 83.9 & 83.7 & 68.8 \\
Capped runtime (s) & 5.25 & 5.25 & 9.88 \\
\midrule
\multicolumn{4}{l}{\textit{With merging (379 instances)}} \\
Completion (\%) & 50.1 & 40.4 & 6.9 \\
Capped runtime (s) & 16.57 & 19.52 & 28.30 \\
\bottomrule
\end{tabular}
\caption{Performance on instances with and without merge attempts in CBS*. Runtimes are mean capped runtimes.}
\label{tab:merge_analysis}
\end{table}

The substantially lower completion rates of all three algorithms on instances involving merging indicate that the structural merging criterion is predominantly triggered on difficult instances. Although joint replanning introduces additional overhead on average, it can also substantially accelerate the search. Among the 147 instances involving merging completed by both CBS and CBS*, CBS* was faster on 50 instances, achieving speedups of at least $2\times$ on 16 instances and up to $39.6\times$.

These results illustrate the computational trade-off of selective merging: joint replanning increases the cost of individual low-level searches but can substantially reduce the number of high-level expansions.

\subsection{Loop Detection and Cache Effectiveness}
Across all 2,000 CBS* runs, the joint-loop detection procedure was invoked 269,867 times, with a total recorded detection time of only 0.59 seconds, accounting for less than 0.004\% of the total runtime of CBS*. These results demonstrate the negligible measured overhead of the joint-loop detection procedure.

The exact low-level result cache achieved a hit rate of 78.2\%, rising to 94.9\% for joint low-level queries. The timeless suffix cache achieved a hit rate of 83.4\%, indicating substantial reuse of unconstrained suffixes across different constrained subproblems. Isolating the runtime benefit of each cache requires a separate ablation study.

\subsection{Comparison with LaCAM}
Although LaCAM achieved the lowest overall runtime, CBS* was faster on 399 of the 1,494 instances completed by both algorithms, with speedups of at least $2\times$ on 59 instances and at least $10\times$ on 13 instances. The largest speedup ($207.3\times$) occurred on a 35-agent instance of \texttt{warehouse-10-20-10-2-1}, where CBS* found an optimal solution in 0.139 seconds, whereas LaCAM required 28.922 seconds to find a solution whose cost was 18.5\% above optimal.

Moreover, CBS* found optimal solutions on 16 of the 22 instances on which LaCAM timed out. All 22 timeouts occurred on warehouse maps with narrow aisles. These observations may partly be attributed to the known limitations of LaCAM's configuration generator in narrow corridors~\cite{okumura2023improving}.

\subsection{Solution Quality}

Whenever multiple optimal algorithms completed the same instance, their solution costs agreed. An optimal reference cost was considered available when at least one optimal algorithm completed before the cutoff; LaCAM* runs that returned only an incumbent without establishing optimality were not used as optimal references.

Across the 1,574 instances for which both a LaCAM solution and an optimal reference cost were available, LaCAM's solutions were on average 2.34\% above optimal. The largest observed relative cost gap was 56.16\%, on \texttt{warehouse-10-20-10-2-1} with five agents. The mean relative cost gap varied substantially across maps (0.20--8.90\%) and generally increased with the number of agents, from 0.65\% for five agents to 3.65\% for 40 agents.

\end{document}